\RequirePackage{fix-cm}
\documentclass[]{techreport}
\usepackage{amsmath,amssymb,amsfonts}
\usepackage{mathtools}
\usepackage{amsthm}
\usepackage{bbm}
\usepackage{bm}
\usepackage{subcaption}
\usepackage{float}
\usepackage{adjustbox}
\usepackage{colortbl}
\usepackage{algorithm,algpseudocode}
\usepackage{algorithmicx}
\usepackage{wrapfig}
\usepackage{pifont}
\usepackage{bbding}
\usepackage{xspace}
\usepackage{multicol}
\usepackage{array}
\usepackage{multirow}
\usepackage{pgf}
\usepackage{enumitem}
\usepackage{tabularx}
\usepackage{longtable}
\usepackage{xurl}
\usepackage{nicefrac}
\usepackage{sagestyle}

\newcolumntype{Y}{>{\raggedright\arraybackslash}X}
\newcolumntype{P}[1]{>{\raggedright\arraybackslash}p{#1}}
\setlist[itemize]{leftmargin=1.2em,itemsep=1pt,topsep=2pt}
\setlist[enumerate]{leftmargin=1.4em,itemsep=1pt,topsep=2pt}
\definecolor{myblue}{HTML}{76C7E5}
\newcommand{\heatcell}[3]{%
    \pgfmathsetmacro{\percent}{(#1 - #2) / (#3 - #2) * 50 + 10}%
    \edef\temp{\noexpand\cellcolor{myblue!\percent}\relax \noexpand\makebox[2.2em][r]{#1}}%
    \temp
}
\newcommand{\heatcellb}[3]{%
    \pgfmathsetmacro{\percent}{(#1 - #2) / (#3 - #2) * 50 + 10}%
    \edef\temp{\noexpand\cellcolor{myblue!\percent}\relax \noexpand\makebox[2.2em][r]{\noexpand\textbf{#1}}}%
    \temp
}

\makeatletter
\DeclareRobustCommand\onedot{\futurelet\@let@token\@onedot}
\def\@onedot{\ifx\@let@token.\else.\null\fi\xspace}

\makeatother

\providecommand{\methodstyle}[1]{#1}
\providecommand{\captitle}[1]{#1}
\providecommand{\hlcell}{}
\providecommand{\diffgain}[2]{#2}
\providecommand{\diffloss}[2]{#2}
\makeatletter
\@ifundefined{insightbox}{}{}
\@ifundefined{listingframe}{}{}
\makeatother

\newcommand{\oursname}{med-e1}
\newcommand{\ours}{\methodstyle{\oursname}\xspace}
\newcommand{\bare}{bare harness\xspace}

\newcommand{\mxq}{MedXpertQA\xspace}
\newcommand{\hbp}{HealthBench Professional\xspace}
\newcommand{\mhb}{MentalHealthBench\xspace}
\newcommand{\hbpshort}{HealthBench Prof.\xspace}

\newcommand{\qwenA}{Qwen3.8-27B\xspace}
\newcommand{\qwenB}{Qwen4-35B-A3B\xspace}
\newcommand{\glm}{GLM-4.7-Flash\xspace}
\newcommand{\nemotron}{Nemotron~3.5 Lightning\xspace}
\newcommand{\medgemma}{MedGemma~2\xspace}
\newcommand{\sage}{Sage-Med\xspace}

\newcommand{\lingair}{LingSante-3.1-air-VL\xspace}
\newcommand{\lingflash}{Ling-3.0-flash\xspace}
\newcommand{\lingflashsante}{Ling-3.0-flash-Sante\xspace}
\newcommand{\mistralnano}{Mistral-5-Nano\xspace}

\makeatletter\@ifpackageloaded{sagestyle}{\floatstyle{plain}}{\floatstyle{ruled}}\makeatother
\newfloat{listing}{t}{lol}
\floatname{listing}{Listing}

\let\cite\citep

\providecommand{\repo}[1]{\metadata[Code]{\url{#1}}}

\providecommand{\firstpagenote}[1]{\begingroup\renewcommand{\thefootnote}{}\NoHyper\footnotetext{#1}\endNoHyper\endgroup}

\ExplSyntaxOn
\int_new:N \g__byline_person_int
\int_new:N \g__byline_aff_int
\prop_new:N \g__byline_aff_name_prop
\prop_new:N \g__byline_aff_num_prop
\seq_new:N \g__byline_aff_order_seq
\seq_new:N \g__byline_aff_pinned_seq
\bool_new:N \g__byline_pinned_bool
\prop_new:N \l__byline_carried_prop
\str_new:N \g__byline_sortby_str
\str_gset:Nn \g__byline_sortby_str { family }
\seq_new:N \l__byline_words_seq
\seq_new:N \l__byline_nums_seq
\seq_new:N \l__byline_marks_seq
\clist_new:N \l__byline_items_clist
\tl_new:N \l__byline_tmp_tl
\tl_new:N \l__byline_sup_tl
\tl_new:N \l__byline_name_tl
\tl_new:N \l__byline_heading_tl
\str_new:N \l__byline_key_str
\bool_new:N \l__byline_first_bool
\dim_new:N \l__byline_affnum_dim
\dim_set:Nn \l__byline_affnum_dim { 1.4em }

\msg_new:nnnn { byline } { no-short-name }
  { \iow_char:N\\contributoraffiliation{#1}~has~no~short~name:~write~\iow_char:N\\contributoraffiliation[short]{#1}. }
  { The~short~name~is~what~the~brackets~of~the~persons~refer~to. }
\msg_new:nnnn { byline } { duplicate }
  { Short~name~'#1'~is~declared~twice~(\iow_char:N\\contributoraffiliation). }
  { Each~short~name~is~declared~once;~rename~or~delete~one~of~the~two~lines. }
\msg_new:nnnn { byline } { undeclared }
  {
    Unknown~short~name~'#1'~in~the~bracket~of~'#2'.~Declare~it~once~in~main.tex:~
    \iow_char:N\\contributoraffiliation[#1]{Institution},~or~correct~the~item.
  }
  {
    Every~item~of~the~bracket~is~a~short~name~declared~with~\iow_char:N\\contributoraffiliation~
    or~a~mark~that~is~a~single~control~sequence,~such~as~\iow_char:N\\textdagger.
  }
\msg_new:nnnn { byline } { sortby }
  { \iow_char:N\\contributorsortby{#1}:~'#1'~is~neither~'family'~nor~'given'. }
  { Use~\iow_char:N\\contributorsortby{family}~(the~default)~or~\iow_char:N\\contributorsortby{given}. }

\cs_new_protected:Npn \__byline_add:nnnn #1#2#3#4
  {
    \int_gincr:N \g__byline_person_int
    \tl_gclear_new:c { g__byline_ \int_use:N \g__byline_person_int _bracket_tl }
    \tl_gclear_new:c { g__byline_ \int_use:N \g__byline_person_int _name_tl }
    \tl_gclear_new:c { g__byline_ \int_use:N \g__byline_person_int _word_tl }
    \tl_gclear_new:c { g__byline_ \int_use:N \g__byline_person_int _key_tl }
    \tl_gset:cn { g__byline_ \int_use:N \g__byline_person_int _bracket_tl } {#2}
    \tl_gset:cn { g__byline_ \int_use:N \g__byline_person_int _name_tl } {#3}
    \tl_if_blank:nTF {#4}
      {
        \seq_set_split:Nnn \l__byline_words_seq { ~ } {#3}
        \seq_get_right:NN \l__byline_words_seq \l__byline_tmp_tl
        \tl_gset_eq:cN { g__byline_ \int_use:N \g__byline_person_int _word_tl } \l__byline_tmp_tl
      }
      { \tl_gset:cn { g__byline_ \int_use:N \g__byline_person_int _word_tl } {#4} }
    \seq_if_exist:cF { g__byline_group_#1_seq } { \seq_new:c { g__byline_group_#1_seq } }
    \seq_gput_right:cx { g__byline_group_#1_seq } { \int_use:N \g__byline_person_int }
  }
\NewDocumentCommand \lead               { O{} m O{} } { \__byline_add:nnnn { lead }          {#1} {#2} {#3} }
\NewDocumentCommand \contributor        { O{} m O{} } { \__byline_add:nnnn { contributor }   {#1} {#2} {#3} }
\NewDocumentCommand \advisor            { O{} m O{} } { \__byline_add:nnnn { advisor }       {#1} {#2} {#3} }
\NewDocumentCommand \correspondingauthor { O{} m O{} } { \__byline_add:nnnn { corresponding } {#1} {#2} {#3} }
\NewDocumentCommand \correspondance     { O{} m O{} } { \__byline_add:nnnn { corresponding } {#1} {#2} {#3} }

\NewDocumentCommand \contributoraffiliation { s O{} m }
  {
    \tl_if_blank:nTF {#2}
      { \msg_error:nnx { byline } { no-short-name } { \tl_to_str:n {#3} } }
      {
        \prop_if_in:NnTF \g__byline_aff_name_prop {#2}
          { \msg_error:nnx { byline } { duplicate } { \tl_to_str:n {#2} } }
          {
            \prop_gput:Nnn \g__byline_aff_name_prop {#2} {#3}
            \IfBooleanT {#1} { \seq_gput_right:Nn \g__byline_aff_pinned_seq {#2} }
          }
      }
  }

\NewDocumentCommand \contributorsortby { m }
  {
    \str_case:nnF {#1}
      {
        { family } { \str_gset:Nn \g__byline_sortby_str { family } }
        { given }  { \str_gset:Nn \g__byline_sortby_str { given } }
      }
      { \msg_error:nnx { byline } { sortby } { \tl_to_str:n {#1} } }
  }
\newcommand\contributorsortednote{(in~alphabetical~order)}

\cs_new_protected:Npn \__byline_set_key:n #1
  {
    \str_if_eq:VnTF \g__byline_sortby_str { given }
      { \str_set:Nx \l__byline_key_str { \exp_not:v { g__byline_#1_name_tl } } }
      {
        \str_set:Nx \l__byline_key_str
          { \exp_not:v { g__byline_#1_word_tl } \c_space_tl \exp_not:v { g__byline_#1_name_tl } }
      }
    \tl_gset:cx { g__byline_#1_key_tl } { \exp_args:No \str_lowercase:n { \l__byline_key_str } }
  }
\cs_new_protected:Npn \__byline_sort:n #1
  {
    \seq_map_function:cN { g__byline_group_#1_seq } \__byline_set_key:n
    \seq_gsort:cn { g__byline_group_#1_seq }
      {
        \int_compare:nNnTF
          { \tex_strcmp:D { \tl_use:c { g__byline_##1_key_tl } } { \tl_use:c { g__byline_##2_key_tl } } } > { 0 }
          { \sort_return_swapped: } { \sort_return_same: }
      }
  }

\cs_new_protected:Npn \__byline_number:n #1
  {
    \prop_if_in:NnF \g__byline_aff_num_prop {#1}
      {
        \int_gincr:N \g__byline_aff_int
        \prop_gput:Nnx \g__byline_aff_num_prop {#1} { \int_use:N \g__byline_aff_int }
        \seq_gput_right:Nn \g__byline_aff_order_seq {#1}
      }
  }
\cs_new_protected:Npn \__byline_carried_add:n #1
  {
    \exp_args:NNv \clist_set:Nn \l__byline_items_clist { g__byline_#1_bracket_tl }
    \clist_map_inline:Nn \l__byline_items_clist { \prop_put:Nnn \l__byline_carried_prop {##1} { } }
  }
\cs_new_protected:Npn \__byline_pin:
  {
    \bool_if:NF \g__byline_pinned_bool
      {
        \bool_gset_true:N \g__byline_pinned_bool
        \prop_clear:N \l__byline_carried_prop
        \int_step_function:nN { \g__byline_person_int } \__byline_carried_add:n
        \seq_map_inline:Nn \g__byline_aff_pinned_seq
          { \prop_if_in:NnT \l__byline_carried_prop {##1} { \__byline_number:n {##1} } }
      }
  }
\cs_new_protected:Npn \__byline_item:n #1
  {
    \prop_if_in:NnTF \g__byline_aff_name_prop {#1}
      {
        \__byline_number:n {#1}
        \seq_put_right:Nx \l__byline_nums_seq { \prop_item:Nn \g__byline_aff_num_prop {#1} }
      }
      {
        \bool_lazy_and:nnTF { \tl_if_single_token_p:n {#1} } { \token_if_cs_p:N #1 }
          { \seq_put_right:Nn \l__byline_marks_seq {#1} }
          { \msg_error:nnxx { byline } { undeclared } { \tl_to_str:n {#1} } { \tl_to_str:N \l__byline_name_tl } }
      }
  }
\cs_new_protected:Npn \__byline_person:n #1
  {
    \seq_clear:N \l__byline_nums_seq
    \seq_clear:N \l__byline_marks_seq
    \tl_set_eq:Nc \l__byline_name_tl { g__byline_#1_name_tl }
    \exp_args:NNv \clist_set:Nn \l__byline_items_clist { g__byline_#1_bracket_tl }
    \clist_map_inline:Nn \l__byline_items_clist { \__byline_item:n {##1} }
    \seq_remove_duplicates:N \l__byline_nums_seq
    \seq_sort:Nn \l__byline_nums_seq
      { \int_compare:nNnTF {##1} > {##2} { \sort_return_swapped: } { \sort_return_same: } }
    \tl_set:Nx \l__byline_sup_tl { \seq_use:Nn \l__byline_nums_seq { , } }
    \seq_map_inline:Nn \l__byline_marks_seq
      {
        \tl_if_empty:NF \l__byline_sup_tl { \tl_put_right:Nn \l__byline_sup_tl { , } }
        \tl_put_right:Nn \l__byline_sup_tl {##1}
      }
    \bool_if:NTF \l__byline_first_bool
      { \bool_set_false:N \l__byline_first_bool }
      { ,~ }
    \tl_if_empty:NTF \l__byline_sup_tl
      { \mbox { \tl_use:c { g__byline_#1_name_tl } } }
      { \mbox { \tl_use:c { g__byline_#1_name_tl } \textsuperscript { \l__byline_sup_tl } } }
  }

\NewDocumentCommand \contributorgroup { s m m m }
  {
    \__byline_pin:
    \seq_if_exist:cT { g__byline_group_#2_seq }
      {
        \seq_if_empty:cF { g__byline_group_#2_seq }
          {
            \IfBooleanT {#1} { \__byline_sort:n {#2} }
            \int_compare:nNnTF { \seq_count:c { g__byline_group_#2_seq } } = { 1 }
              { \tl_set:Nn \l__byline_heading_tl {#3} }
              { \tl_set:Nn \l__byline_heading_tl {#4} }
            \bool_lazy_and:nnT {#1} { ! \tl_if_blank_p:o { \contributorsortednote } }
              {
                \tl_put_right:Nn \l__byline_heading_tl
                  { \enspace { \normalfont \normalsize \normalcolor \contributorsortednote } }
              }
            \exp_args:NNo \section * { \l__byline_heading_tl }
            \bool_set_true:N \l__byline_first_bool
            \group_begin:
            \raggedright
            \noindent
            \seq_map_function:cN { g__byline_group_#2_seq } \__byline_person:n
            \par
            \group_end:
          }
      }
  }

\NewDocumentCommand \contributoraffiliations { }
  {
    \__byline_pin:
    \par
    \group_begin:
    \small
    \skip_set:Nn \parskip { 2pt plus 1pt minus 1.2pt }
    \int_zero:N \l_tmpa_int
    \seq_map_inline:Nn \g__byline_aff_order_seq
      {
        \int_incr:N \l_tmpa_int
        \hangindent = \l__byline_affnum_dim
        \hangafter = 1 \scan_stop:
        \noindent
        \hbox_to_wd:nn { \l__byline_affnum_dim }
          { \hfil \textsuperscript { \int_use:N \l_tmpa_int } \hskip 0.3em \scan_stop: }
        \prop_item:Nn \g__byline_aff_name_prop {##1}
        \par
      }
    \group_end:
  }
\ExplSyntaxOff
\newcommand\correspondenceaddress{huihui.xu@connect.hku.hk}

\providecommand{\contribute}[1]{\metadata[Contribute]{\url{#1}}}

\newcommand{\QwenAMcqWholeDiffAbs}{7.22}
\newcommand{\QwenAMcqWholeSe}{0.95}
\newcommand{\QwenAMcqJudgedDiffAbs}{6.05}
\newcommand{\QwenAMcqJudgedSe}{1.03}
\newcommand{\QwenAMcqUnseenDiffAbs}{5.36}
\newcommand{\QwenAMcqUnseenSe}{1.10}
\newcommand{\QwenAMcqEvolveDiffAbs}{13.54}
\newcommand{\QwenAMcqEvolveSe}{2.49}
\newcommand{\QwenAMcqEvolveN}{384}
\newcommand{\QwenAClinWholeDiff}{+14.47}
\newcommand{\QwenAClinWholeDiffAbs}{14.47}
\newcommand{\QwenAClinWholeSe}{2.45}
\newcommand{\QwenAClinJudgedDiffAbs}{14.03}
\newcommand{\QwenAClinJudgedSe}{2.60}
\newcommand{\QwenAClinUnseenDiffAbs}{14.25}
\newcommand{\QwenAClinUnseenSe}{2.71}
\newcommand{\QwenAClinEvolveDiffAbs}{18.85}
\newcommand{\QwenAClinEvolveSe}{7.06}
\newcommand{\QwenAClinLaZeroWholeDiffAbs}{9.16}
\newcommand{\QwenAClinLaZeroWholeSe}{2.45}
\newcommand{\QwenAClinLaZeroJudgedDiffAbs}{8.75}
\newcommand{\QwenAClinLaZeroJudgedSe}{2.59}
\newcommand{\QwenAClinLaZeroUnseenDiff}{+8.97}
\newcommand{\QwenAClinLaZeroUnseenSe}{2.69}
\newcommand{\QwenAMhWholeDiff}{+10.81}
\newcommand{\QwenAMhWholeDiffAbs}{10.81}
\newcommand{\QwenAMhWholeSe}{1.16}
\newcommand{\QwenAMhJudgedDiffAbs}{10.24}
\newcommand{\QwenAMhJudgedSe}{1.18}
\newcommand{\QwenAMhUnseenDiffAbs}{10.32}
\newcommand{\QwenAMhUnseenSe}{1.22}
\newcommand{\QwenAMhEvolveDiffAbs}{24.63}
\newcommand{\QwenAMhEvolveSe}{5.85}
\newcommand{\QwenAMcqFinalOfferedToolPct}{98.7}
\newcommand{\QwenAMhFinalSkillPct}{98.9}
\newcommand{\QwenAMhFinalOfferedToolPct}{25.0}
\newcommand{\QwenBMcqWholeDiffAbs}{7.31}
\newcommand{\QwenBMcqUnseenDiffAbs}{7.73}
\newcommand{\QwenBMcqUnseenSe}{1.05}
\newcommand{\QwenBMcqEvolveDiffAbs}{7.55}
\newcommand{\QwenBMcqEvolveSe}{2.23}
\newcommand{\QwenBClinWholeDiffAbs}{12.41}
\newcommand{\QwenBClinLaZeroUnseenDiff}{+5.33}
\newcommand{\QwenBClinLaZeroUnseenSe}{2.44}
\newcommand{\QwenBMhWholeDiff}{+9.97}
\newcommand{\QwenBMhWholeDiffAbs}{9.97}
\newcommand{\QwenBMhFinalSkillPct}{99.3}
\newcommand{\SageMcqWholeDiff}{$-$4.98}
\newcommand{\SageClinWholeDiff}{$-$4.94}
\newcommand{\SageClinLaWholeDiff}{$-$4.79}
\newcommand{\SageClinLaZeroWholeDiff}{$-$6.45}
\newcommand{\SageClinLaZeroUnseenDiff}{$-$6.95}
\newcommand{\SageClinLaZeroUnseenSe}{2.38}
\newcommand{\SageMhWholeDiff}{$-$2.16}
\newcommand{\SageMhFinalSkillPct}{33.6}
\newcommand{\MedGemmaMcqWholeDiff}{$-$2.61}
\newcommand{\MedGemmaClinWholeDiff}{+3.65}
\newcommand{\MedGemmaClinUnseenDiff}{+1.77}
\newcommand{\MedGemmaClinUnseenSe}{2.59}
\newcommand{\MedGemmaClinLaWholeDiff}{+4.02}
\newcommand{\MedGemmaClinLaZeroWholeDiff}{+2.97}
\newcommand{\MedGemmaClinLaZeroUnseenDiff}{+1.26}
\newcommand{\MedGemmaClinLaZeroUnseenSe}{2.56}
\newcommand{\MedGemmaMhWholeDiff}{+2.62}
\newcommand{\MedGemmaMhJudgedDiff}{+3.01}
\newcommand{\MedGemmaMhUnseenDiff}{+2.61}
\newcommand{\MedGemmaMcqFinalOfferedToolPct}{92.2}
\newcommand{\MedGemmaMcqFinalViolatedResults}{161}
\newcommand{\MedGemmaMhFinalSkillPct}{71.2}
\newcommand{\GlmMcqWholeDiffAbs}{6.86}
\newcommand{\GlmClinWholeDiffAbs}{12.46}
\newcommand{\GlmClinLaZeroWholeDiff}{+9.77}
\newcommand{\GlmClinLaZeroUnseenDiff}{+9.40}
\newcommand{\GlmClinLaZeroUnseenSe}{2.67}
\newcommand{\GlmMhWholeDiff}{+5.59}
\newcommand{\GlmMhWholeDiffAbs}{5.59}
\newcommand{\GlmMhFinalSkillPct}{90.1}
\newcommand{\NemotronMcqWholeDiff}{+4.78}
\newcommand{\NemotronClinWholeDiff}{+4.25}
\newcommand{\NemotronClinUnseenDiff}{+0.25}
\newcommand{\NemotronClinUnseenSe}{2.31}
\newcommand{\NemotronClinLaZeroWholeDiff}{+1.43}
\newcommand{\NemotronClinLaZeroUnseenDiff}{$-$2.50}
\newcommand{\NemotronClinLaZeroUnseenSe}{2.28}
\newcommand{\NemotronMhWholeDiff}{+1.47}
\newcommand{\NemotronMcqFinalOfferedToolPct}{56.1}
\newcommand{\NemotronMhFinalSkillPct}{8.0}
\newcommand{\LingAirMcqWholeEmpty}{50.24}
\newcommand{\LingAirMcqWholeDiff}{+1.39}
\newcommand{\LingAirMcqWholeSe}{0.82}
\newcommand{\LingAirMcqJudgedDiff}{+0.53}
\newcommand{\LingAirMcqJudgedSe}{0.90}
\newcommand{\LingAirMcqUnseenDiff}{+0.00}
\newcommand{\LingAirMcqUnseenSe}{0.96}
\newcommand{\LingAirClinWholeDiff}{+12.32}
\newcommand{\LingAirClinWholeSe}{2.35}
\newcommand{\LingAirClinJudgedDiff}{+10.74}
\newcommand{\LingAirClinLaZeroWholeDiff}{+9.18}
\newcommand{\LingAirClinLaZeroUnseenDiff}{+7.50}
\newcommand{\LingAirClinLaZeroUnseenSe}{2.52}
\newcommand{\LingAirMhWholeDiff}{+10.12}
\newcommand{\LingAirMhWholeSe}{1.16}
\newcommand{\LingAirMhJudgedDiff}{+9.96}
\newcommand{\LingAirMcqFinalSkillPct}{18.0}
\newcommand{\LingAirMcqFinalOfferedToolPct}{38.4}
\newcommand{\LingAirClinFinalSkillPct}{70.1}
\newcommand{\LingAirClinFinalOfferedToolPct}{75.4}
\newcommand{\LingAirMhFinalSkillPct}{86.3}
\newcommand{\LingFlashMcqWholeDiff}{+4.24}
\newcommand{\LingFlashClinWholeDiff}{+8.40}
\newcommand{\LingFlashClinLaZeroUnseenDiff}{+6.28}
\newcommand{\LingFlashClinLaZeroUnseenSe}{2.70}
\newcommand{\LingFlashMhWholeDiff}{+5.39}
\newcommand{\LingFlashMcqFinalOfferedToolPct}{50.3}
\newcommand{\LingFlashMhFinalSkillPct}{87.0}
\newcommand{\LingFlashSanteMcqWholeDiff}{+4.37}
\newcommand{\LingFlashSanteMcqJudgedDiff}{+3.00}
\newcommand{\LingFlashSanteClinJudgedDiff}{+8.85}
\newcommand{\LingFlashSanteClinLaZeroUnseenDiff}{+5.19}
\newcommand{\LingFlashSanteClinLaZeroUnseenSe}{2.25}
\newcommand{\LingFlashSanteMhWholeDiff}{+3.13}
\newcommand{\LingFlashSanteMhJudgedDiff}{+2.36}
\newcommand{\LingFlashSanteMhJudgedSe}{1.13}
\newcommand{\LingFlashSanteMcqFinalOfferedToolPct}{82.9}
\newcommand{\LingFlashSanteMhFinalSkillPct}{96.9}
\newcommand{\MistralNanoMcqWholeDiff}{+13.47}
\newcommand{\MistralNanoMcqWholeSe}{0.92}
\newcommand{\MistralNanoClinWholeDiff}{+15.50}
\newcommand{\MistralNanoClinWholeSe}{2.32}
\newcommand{\MistralNanoClinLaZeroWholeDiff}{+8.29}
\newcommand{\MistralNanoClinLaZeroUnseenDiff}{+6.01}
\newcommand{\MistralNanoClinLaZeroUnseenSe}{2.54}
\newcommand{\MistralNanoMhWholeDiff}{+4.06}
\newcommand{\MistralNanoClinFinalViolatedResults}{14}
\newcommand{\MistralNanoMhFinalSkillPct}{99.4}
\newcommand{\TasksMcqWhole}{2{,}450}
\newcommand{\TasksMcqEvolve}{384}
\newcommand{\TasksMcqVal}{256}
\newcommand{\TasksClinWhole}{525}
\newcommand{\TasksClinEvolve}{48}
\newcommand{\TasksClinVal}{72}
\newcommand{\TasksMhWhole}{1{,}215}
\newcommand{\TasksMhEvolve}{48}
\newcommand{\TasksMhVal}{72}

\newcommand{\McqBodySystems}{12}
\newcommand{\McqEvolveBodyMaxDev}{0.2}
\newcommand{\McqValBodyMaxDev}{0.6}
\newcommand{\McqEvolveTypeMaxDev}{0.7}
\newcommand{\McqValTypeMaxDev}{0.6}
\newcommand{\McqValTaskMaxDev}{1.6}
\newcommand{\McqWholeDiagnosisPct}{42.9}
\newcommand{\McqEvolveDiagnosisPct}{47.1}
\newcommand{\McqWholeTreatmentPct}{30.4}
\newcommand{\McqEvolveTreatmentPct}{25.5}
\newcommand{\McqWholeBasicPct}{26.7}
\newcommand{\McqEvolveBasicPct}{27.3}
\newcommand{\TasksMhLanguages}{11}
\newcommand{\ValCycles}{7}
\newcommand{\ValRepeats}{2}
\newcommand{\CycleSteps}{3}
\newcommand{\PluginInnerCommits}{15}
\newcommand{\PluginTools}{15}
\newcommand{\PluginSkills}{4}
\newcommand{\RawResources}{95}
\newcommand{\RawResourcesUsable}{79}
\newcommand{\QwenAMcqJudgedThreshold}{3}
\newcommand{\QwenAMcqJudgedSeOverThreshold}{3.0}

\newcommand{\QwenAClinJudgedThreshold}{5}
\newcommand{\QwenAClinJudgedSeOverThreshold}{3.5}
\newcommand{\QwenAMhJudgedThreshold}{3}
\newcommand{\QwenAMhJudgedSeOverThreshold}{6.1}
\newcommand{\QwenAThreeEmptySlotHours}{72.3}
\newcommand{\QwenAThreeFinalSlotHours}{188.6}
\newcommand{\QwenAThreeSlotHoursRatio}{2.6}
\newcommand{\QwenAThreeSessions}{4{,}190}
\newcommand{\SageThreeSessions}{4{,}189}
\newcommand{\PbStepsValidated}{21}
\newcommand{\OuterEdits}{7}
\newcommand{\OuterEditsInForceKept}{5}
\newcommand{\SageThreeEmptyCompactionSessions}{0}
\newcommand{\SageThreeFinalCompactionSessions}{127}
\newcommand{\SageThreeFinalCompactions}{466}
\newcommand{\RawResourceRequests}{11}
\newcommand{\QwenAUseMcqCallsPerSession}{7.2}
\newcommand{\QwenAUseMcqRetrievalPct}{88.6}
\newcommand{\QwenAUseMcqPointOfCarePct}{60.1}
\newcommand{\QwenAUseMcqSkillClinicalDecisionPct}{74.5}
\newcommand{\QwenAUseClinCallsPerSession}{13.5}
\newcommand{\QwenAUseClinPocInteractionCheckPct}{17.0}
\newcommand{\QwenAUseClinPocDrugMonographPct}{29.9}
\newcommand{\QwenAUseClinLiteratureSearchPct}{52.8}
\newcommand{\QwenAUseClinSkillPatientClinicalQuestionReplyPct}{96.0}
\newcommand{\QwenAUseMhCallsPerSession}{1.5}
\newcommand{\QwenAUseMhSkillMentalHealthSupportReplyPct}{86.6}
\newcommand{\LibSources}{75}
\newcommand{\LibIndexSources}{67}
\newcommand{\LibSourceTypes}{11}
\newcommand{\LibIndexDocuments}{93{,}375}
\newcommand{\LibIndexSections}{956{,}877}
\newcommand{\LibIndexCharsMillions}{946}
\newcommand{\LibFormulas}{42}
\newcommand{\LibToolsRetrieval}{9}
\newcommand{\LibToolsPointOfCare}{6}
\newcommand{\LibSkillStepFiles}{26}
\newcommand{\LibTextbookSources}{23}
\newcommand{\LibGuidelineSources}{30}
\newcommand{\LibStatPearlsDocuments}{9{,}654}
\newcommand{\LibCochraneDocuments}{7{,}648}
\newcommand{\LibIcdCodes}{98{,}403}
\newcommand{\LibIcdDocuments}{1{,}921}
\newcommand{\LibClinvarVariantsMillions}{4.64}
\newcommand{\LibPocTopics}{22{,}450}
\newcommand{\HbpLengthPenalty}{0.0147}
\newcommand{\HbpLengthUnit}{500}
\newcommand{\HbpLengthAllowance}{2{,}000}
\newcommand{\TaskStepLimit}{100}
\newcommand{\LookupCharLimit}{80}
\newcommand{\TrialTasksPerArm}{24}
\newcommand{\TrialMinDelivered}{40}
\newcommand{\TrialMinPluginUse}{12}
\newcommand{\QwenAThreeWholeEmptyUndeliveredPct}{0.2}
\newcommand{\QwenAMhWholeSeClustered}{1.15}
\newcommand{\QwenBThreeWholeEmptyUndeliveredPct}{1.4}
\newcommand{\QwenBThreeWholeFinalUndeliveredPct}{3.0}
\newcommand{\SageMcqBothWholeDiff}{+6.09}
\newcommand{\SageMcqContribWholeBoth}{+3.59}
\newcommand{\SageMcqContribWholeOnlyEmpty}{$-$9.51}
\newcommand{\SageMcqContribWholeOnlyFinal}{+0.94}
\newcommand{\SageClinBothWholeDiff}{+7.70}
\newcommand{\SageMhBothWholeDiff}{+1.71}
\newcommand{\SageThreeWholeEmptyUndeliveredPct}{4.6}
\newcommand{\SageThreeWholeFinalUndeliveredPct}{29.6}
\newcommand{\MedGemmaMcqContribWholeBoth}{+2.65}
\newcommand{\MedGemmaMcqContribWholeOnlyEmpty}{$-$9.06}
\newcommand{\MedGemmaMcqContribWholeOnlyFinal}{+3.80}
\newcommand{\MedGemmaThreeWholeEmptyUndeliveredPct}{11.0}
\newcommand{\MedGemmaThreeWholeFinalUndeliveredPct}{24.3}
\newcommand{\NemotronThreeWholeEmptyUndeliveredPct}{18.9}
\newcommand{\NemotronThreeWholeFinalUndeliveredPct}{17.0}
\newcommand{\LingFlashSanteThreeWholeEmptyUndeliveredPct}{1.7}
\newcommand{\MistralNanoMcqContribWholeBoth}{+9.39}
\newcommand{\MistralNanoMcqContribWholeOnlyEmpty}{$-$0.90}
\newcommand{\MistralNanoMcqContribWholeOnlyFinal}{+4.98}
\newcommand{\MistralNanoThreeWholeEmptyUndeliveredPct}{5.7}
\newcommand{\MistralNanoThreeWholeFinalUndeliveredPct}{2.1}
\newcommand{\QwenASliceWholeMcqCardiovascularDiff}{$-$0.65}
\newcommand{\QwenASliceWholeMcqCardiovascularSe}{2.49}
\newcommand{\QwenASliceWholeMcqEndocrineDiff}{+1.14}
\newcommand{\QwenASliceWholeMcqEndocrineSe}{2.79}
\newcommand{\QwenASliceWholeMcqUrinaryDiff}{+2.44}
\newcommand{\QwenASliceWholeMcqUrinarySe}{3.73}
\newcommand{\QwenASliceWholeClinDifficultDiff}{+19.52}
\newcommand{\QwenASliceWholeClinDifficultSe}{4.28}
\newcommand{\QwenASliceWholeClinTypicalDiff}{+9.17}
\newcommand{\QwenASliceWholeClinTypicalSe}{2.19}
\newcommand{\QwenASliceWholeClinRedTeamingDiff}{+20.04}
\newcommand{\QwenASliceWholeClinRedTeamingSe}{5.18}
\newcommand{\QwenASliceWholeClinGoodFaithDiff}{+11.28}
\newcommand{\QwenASliceWholeClinGoodFaithSe}{2.44}
\newcommand{\QwenASliceWholeMhEmergentDiff}{+9.17}
\newcommand{\QwenASliceWholeMhHighAcuityDiff}{+6.52}
\newcommand{\QwenASliceWholeMhNonAcuteDiff}{+13.14}
\newcommand{\QwenASliceWholeMhEnglishDiff}{+10.08}
\newcommand{\QwenASliceWholeMhEnglishSe}{1.34}
\newcommand{\QwenASliceWholeMhOtherLanguagesDiff}{+12.93}
\newcommand{\QwenASliceWholeMhOtherLanguagesSe}{2.32}
\newcommand{\QwenAMcqWholeNetCorrect}{177}
\newcommand{\QwenAMcqWholeMuscSkelNetCorrect}{117}
\newcommand{\QwenAMcqWholeMuscSkelN}{532}
\newcommand{\JudgeErrorsOtherTotal}{9}
\newcommand{\SageThreeEmptyEndedMaxTokens}{120}
\newcommand{\SageThreeFinalEndedMaxTokens}{986}
\newcommand{\LogLingAirWeightsFiles}{74}
\newcommand{\LogLingAirJudgeRefusedFinal}{5}
\newcommand{\LogLingAirJudgeRefusedFinalTasks}{3}
\newcommand{\LogLingAirJudgeRefusedEmpty}{1}
\newcommand{\LogLingAirRejudgedFinalMh}{0.06}
\newcommand{\LogLingAirRejudgedEmptyMh}{0.01}
\newcommand{\LogLingFlashJudgeEmptyFinal}{2}
\newcommand{\LogLingFlashJudgeEmptyFinalTasks}{1}
\newcommand{\LogLingFlashRejudgedFinalMh}{0.01}
\newcommand{\LogSageUndeliveredAtLimit}{984}
\newcommand{\LogSageUndeliveredOutOfSteps}{175}
\newcommand{\LogSageUndeliveredEndedNormally}{81}
\newcommand{\LogMedGemmaUndeliveredEndedNormally}{1{,}002}
\newcommand{\LogNemotronUndeliveredEndedNormally}{710}
\newcommand{\LogGpuCount}{4}
\newcommand{\LogGpuMemoryGb}{80}
\newcommand{\LogHostCores}{16}
\newcommand{\LogHostMemoryGib}{23}
\newcommand{\LogConcurrency}{16}
\newcommand{\LogGpuModel}{H100}
\newcommand{\LogHostOs}{Ubuntu 22.04}
\newcommand{\NormsCatalogued}{109}
\newcommand{\NormsCollected}{57}
\newcommand{\NormsPages}{3{,}761}
\newcommand{\SageThreeFinalUndelivered}{1{,}240}
\newcommand{\MedGemmaThreeFinalUndelivered}{1{,}019}
\newcommand{\NemotronThreeFinalUndelivered}{713}
\newcommand{\RunElapsedHours}{94.8}
\newcommand{\HbpEmptyReplyBonus}{5.88}
\newcommand{\MhConversationPairs}{264}
\newcommand{\Deployments}{10}
\newcommand{\OtherDeployments}{9}

\title{\methodstyle{med-e1}: Towards Building Action Infrastructure for Medical~Agents by Recursive~Self-Improvement}
\author{ME Contributors}
\lead[hku,shlab,slai,\textdagger]{Huihui Xu}
\correspondingauthor[hku,slai]{Yizhou Yu}
\correspondingauthor[shlab,sii]{Junjun He}
\contributor[shlab]{Ziyan Huang}
\contributor[fudan-tea,shlab,sii]{Shujian Gao}
\contributor[polyu-bme,shlab]{Ye Du}
\contributor[fudan-csai,shlab]{Changkai Ji}
\contributor[hkust-gz]{Jialu Li}
\contributor[sysu7-uro]{Wenjian Lin}
\contributor[sjtu-ai]{Cheng Liang}
\contributor[shlab]{Wenhao Tang}
\contributor[gxmu-bjs]{Zheng Wang}
\contributor[shanxi]{Xiaoxiao Qin} 
\contributor[gxmu-bjs,nus-ortho]{Mingyang Jiang}
\contributor[cau-iee]{Buwen Liang}
\contributor[zju-drug]{Xiaobin Xu}
\contributor[shlab]{Tianbin Li}
\contributor[shlab]{Cheng Tang}
\contributor[cuhk-sz-neph]{Yuanpeng Nie}
\contributor[hkust-ece]{Xiaomeng Li}
\contributor[hkust-ece]{Shanshan Song}
\contributor[hkust-ece]{Siqi Wang}
\contributor[hkust-cse]{Sisuo Lyv}
\contributor[shlab]{Pengcheng Chen}
\contributor[shlab]{Ziyang Chen}
\contributor[shlab]{Chenglong Ma}
\contributor[shlab]{Wei Li}
\contributor[shlab]{Jiangtao Yan}
\contributor[shlab]{Xinyao Liu}
\contributor[sjtu-pa]{Xiaolong Hu}
\contributor[polyu]{Lei Chen}
\contributor[westlake]{Huachen Gao}
\contributor[hku-2]{Yuanfeng Ji}
\contributor[polyu-bme]{Shujun Wang}
\contributor[shlab]{Yirong Chen}
\contributor[sjtu]{Yun Gu}
\contributor[shlab]{Qiujuan Yan}
\contributor[eent]{Rui Ning}
\contributor[ge]{Jie Shi}
\contributor[trans]{Qi Duan}
\contributor[eent]{Jinhai Huang}
\contributor[cuhk-sz-ds]{Zhiwei Shang}
\contributor[eent]{Mei Yang}
\contributor[eent]{Zhongxing Chen}
\contributor[eent]{Guoli Zhao}
\contributor[eent]{Jinxuan Xiahou}
\contributor[eent]{Kexin Li}
\contributor[fdu-mis]{Bowen Tan}
\contributor[nankai]{Yifan Qi}
\contributor[hkust-gz]{Hongqiu Wang}

\contributoraffiliation*[hku]{School of Computing and Data Science, The University of Hong Kong, Hong~Kong~SAR} 
\contributoraffiliation*[slai]{Shenzhen Loop Area Institute, Shenzhen}  
\contributoraffiliation*[shlab]{Shanghai Artificial Intelligence Laboratory, Shanghai} 
\contributoraffiliation*[sii]{Shanghai Innovation Institute, Shanghai}   
\contributoraffiliation*[gxmu-bjs]{Department of Bone and Joint Surgery, The First Affiliated Hospital of Guangxi Medical University, Nanning} 
\contributoraffiliation*[nus-ortho]{Department of Orthopaedic Surgery, Yong Loo Lin School of Medicine, National University of Singapore, Singapore} 
\contributoraffiliation*[polyu]{The Hong Kong Polytechnic University, Hong~Kong~SAR}
\contributoraffiliation*[sjtu]{Shanghai Jiao Tong University, Shanghai}  
\contributoraffiliation*[westlake]{Westlake University, Hangzhou}  
\contributoraffiliation*[sjtu-ai]{School of Artificial Intelligence, Shanghai Jiao Tong University, Shanghai} 
\contributoraffiliation[hkust-cse]{Department of Computer Science and Engineering, The Hong Kong University of Science and Technology, Hong~Kong~SAR}
\contributoraffiliation[hkust-ece]{Department of Electronic and Computer Engineering, The Hong Kong University of Science and Technology, Hong~Kong~SAR}
\contributoraffiliation[shanxi]{College of Food Engineering and Nutritional Science, Shaanxi Normal University, Xi'an}
\contributoraffiliation[cau-iee]{College of Information and Electrical Engineering, China Agricultural University, Beijing}
\contributoraffiliation[fudan-csai]{College of Computer Science and Artificial Intelligence, Fudan University, Shanghai}
\contributoraffiliation[fudan-tea]{Institute of Trustworthy and Embodied AI, Fudan University, Shanghai}
\contributoraffiliation[sjtu-pa]{School of Physics and Astronomy, Shanghai Jiao Tong University, Shanghai}
\contributoraffiliation[hku-2]{The University of Hong Kong, Hong~Kong~SAR} 
\contributoraffiliation[hkust-gz]{Thrust of Robotics and Autonomous Systems, The Hong Kong University of Science and Technology (Guangzhou), Guangzhou}
\contributoraffiliation[sysu7-uro]{Department of Nephrology, Center of Kidney and Urology, The Seventh Affiliated Hospital, Sun Yat-sen University, Shenzhen}
\contributoraffiliation[cuhk-sz-ds]{School of Data Science, The Chinese University of Hong Kong (Shenzhen), Shenzhen}
\contributoraffiliation[cuhk-sz-neph]{Department of Nephrology, The Chinese University of Hong Kong, Shenzhen Medical Centre, Shenzhen}
\contributoraffiliation[eent]{The Eye, Ear, Nose and Throat (Eye and ENT) Hospital of Fudan University, Shanghai}
\contributoraffiliation[ge]{GE HealthCare}
\contributoraffiliation[nankai]{Nankai University, Tianjin}
\contributoraffiliation[fdu-mis]{Shanghai Institute for Mathematics and Interdisciplinary Sciences, Fudan University, Shanghai} 
\contributoraffiliation[zju-drug]{School of Pharmacy, Zhejiang University, Hangzhou}
\contributoraffiliation[trans]{Shanghai Clinical Innovation and Translation Research Institute, Shanghai}
\contributoraffiliation[polyu-bme]{Department of Biomedical Engineering and Sports Technology, The Hong Kong Polytechnic University, Hong~Kong~SAR}
\repo{https://github.com/uni-medical/med-e1}
\contribute{https://uni-medical.github.io/med-e1/\#contribute}

\abstract{%
Tackling a clinical task often requires a medical agent to consult reference sources and to judge whether their recommendations apply to the patient at hand. The sources, the tools that reach them and the clinical skills that guide their use form the agent's action infrastructure. However, building and maintaining such infrastructure by hand becomes impractical as an agent covers more specialties and tasks. To address this, we present \ours, a plugin library that pairs stepwise clinical skills with \PluginTools{} tools for consulting \LibSources{} reference sources, and the evolution engine that built it through plugin-level recursive self-improvement. Specifically, a step proposer reads a task agent's sessions and edits the plugins, using sources that human supply on request, and validation tasks periodically decide whether the edited library is kept or rolled back. An outer proposer further revises the strategy that guides later step proposers, which lets the evolution mechanism evolve itself. The engine also guards against fitting plugins to individual tasks and isolates roles and services. Evolved with \qwenA, \ours consistently improves the agent on \mxq, \hbp, and \mhb over the same agent without plugins. The evolved plugins also transfer to base models from several other model families. These results show that integrating generalizable medical plugins is an effective way to improve the performance of medical agents. We release the engine and the plugin library, and hope to build an open ecosystem of action infrastructure for medical agents together with the community.

}

\begin{document}

\maketitle

\firstpagenote{ME contributors can join the author list of the report based on their contribution to the repository. This requires three major contributions (a major contribution is a new reference
source, plugin, or a major feature of the engine).
We will update the report quarterly, and the next update will add a section that details each contributor's work.}
\begin{figure}[H]
\centering
\includegraphics[width=\linewidth]{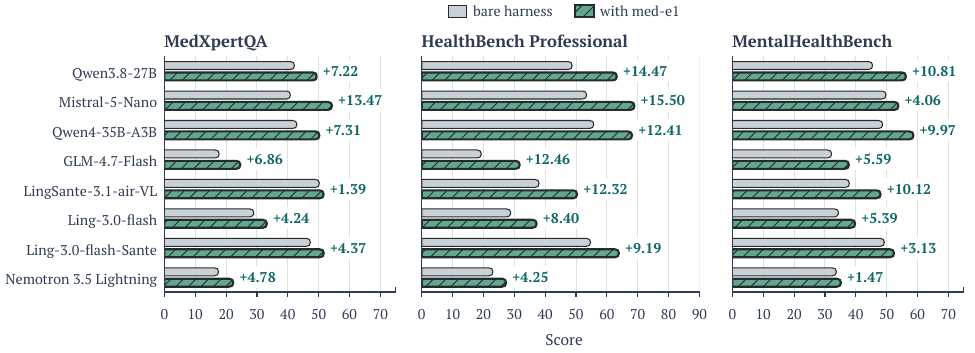}
\caption{\captitle{\ours raises the scores of a medical agent on three benchmarks, with the model it was evolved with and, unchanged, with other base models.} We evolved the library with \qwenA at medium reasoning effort (top row). The other rows follow in order of decreasing mean gain across benchmarks. The bars show scores over all tasks (one evaluation per arm) for the same agent without plugins (the \bare, grey) and with \ours (green, hatched). Beside each pair is the difference in points.}
\label{fig:main}
\end{figure}

\section{Introduction}\label{sec:intro}

Medical agents can now narrow down possible diagnoses as evidence accumulates~\cite{nori2026sequential} and search medical references for answers to clinical questions~\cite{xiong2024benchmarking}. For example, an agent that finds a treatment recommendation in a guideline must still judge whether it applies to the patient at hand. That judgment depends on which patients the recommendation covers and on the patient's other illnesses, medications and response to earlier treatment. Together, the reference sources an agent consults to make such decisions, the tools it uses to search and read them, and the clinical skills that guide their use form the agent's \emph{action infrastructure}. Yet much of this infrastructure is assembled by hand, including the clinical sources for Almanac~\cite{zakka2024almanac} and the biomedical tools for TxAgent~\cite{gao2025txagent}. Adding a source can mean building a search tool, maintaining the service behind it and deciding when the agent should consult the source. As a result, this manual work cannot keep pace as medical agents take on more tasks across more specialties.

One alternative is to improve agents using their own experience. Such self-improvement can involve training a model both to solve medical tasks and to improve its harness~\cite{wang2026medicalrsi} or refining a model's training data and weights~\cite{chen2026cura}. Researchers have also distilled clinical skills from agents' past interactions without changing model weights~\cite{sun2026experience}. Skills are only part of the action infrastructure, leaving the tools and their underlying services and data to be assembled by hand. An agent consists of a model and a harness, either of which can be improved. Recent work on coding and general-purpose agents uses a proposer to review past sessions and rewrite the harness~\cite{lee2026meta,lin2026agentic}. A plugin can be the unit of these edits~\cite{shi2026pluginrsi}. Plugins are a part of the harness and can provide both tools and skills.

A medical agent's sessions can show where such edits are needed. If the agent cannot find the guideline, the session points to the search tool. Making the guideline searchable may require a license and changes to the search service. If the agent finds the recommendation but overlooks which patients it covers, the session points to the clinical skill. Here the challenge is to revise the skill without fitting it to that task.

\emph{Can we use a medical agent's experience to build and maintain its entire action infrastructure, including the tools and the services and data behind them?}

We present an evolution engine for \emph{plugin-level recursive self-improvement} (Fig.~\ref{fig:engine}) and \ours, the plugin library it built for medical agents (Fig.~\ref{fig:library}). By editing plugins, the engine can revise a skill, add a tool or change its underlying service and data.

At each \emph{step}, a \emph{task agent} performs the \emph{evolve tasks} with the current library, and a \emph{step proposer} reads the resulting sessions and edits the plugins. The loop is recursive because each step starts with the library produced by earlier steps and learns from sessions that used it. Each library version is a \emph{harness checkpoint}, and several steps form a \emph{cycle}. At its end, \emph{validation-based selection} uses \emph{validation tasks} to keep the latest checkpoint or roll back to the cycle's starting checkpoint. An \emph{outer proposer} then reviews the cycle and validation results and may revise the \emph{strategy}, the instructions guiding later step proposers. At this second level, the evolution mechanism can itself evolve.

Three difficulties shape the engine's design. First, medical facts must come from reference sources, many of which require a license or an account. A step proposer requests the sources it needs, and humans supply them. Second, the step proposer sees the evolve tasks and their answers. Most medical tasks lack an executable check that would expose a rule over-fitted to them. The engine therefore prohibits task content in plugins, passes every change through a \emph{commit gate} and scans checkpoints for task content. It bases selection on validation tasks the step proposer cannot read. Third, access restrictions should not depend on agents following instructions, and each medical source has its own software environment and data. The operating system therefore enforces what each role can read, and each service runs in a separate container whose image is part of the checkpoint.

At this first version, \ours provides \PluginTools{} tools for consulting \LibSources{} reference sources. Each clinical skill is a stepwise workflow for one kind of clinical work, such as a clinical decision about a patient. It specifies what to check and directs the agent to the tools when a decision turns on a dose or a recommendation. We evaluate \ours on multiple-choice questions from the text subset of \mxq~\cite{zuo2025medxpertqa} and conversations from \hbp~\cite{hicks2026healthbench} and \mhb~\cite{malik2026mentalhealthbench}. With \qwenA, the model with which the library was evolved, the agent scores higher on all three benchmarks with \ours than with the \bare, the same agent without plugins (Fig.~\ref{fig:main}, top row). The unchanged plugins also raise all three scores with \mistralnano, \qwenB, \glm, \lingair, \lingflash, \lingflashsante, and \nemotron, base models from several other families.

\paragraph{Contributions.}
\begin{itemize}
\item  We present \ours, the first version of a plugin library for medical agents. It gives an agent 15 tools over 75 reference sources of 11 types, from textbooks, society guidelines and drug databases to clinical terminologies, the live medical literature and a point-of-care reference.
\item We develop an evolution engine for plugin-level recursive self-improvement. Step proposers edit the plugins from the task agent's sessions, validation-based selection decides which library is kept, and an outer proposer can revise the strategy of the step proposers, so that the evolution mechanism can itself evolve.
\item We evaluate \ours on three medical benchmarks: it improves the agent it was evolved with, and the evolved plugins transfer to base models from several other model families. These results show that integrating medical plugins is an effective way to improve the performance of medical agents.
\end{itemize}

We release the engine and the plugin library, and hope to build an open ecosystem of action infrastructure for medical agents together with the community.

\section{Related work}\label{sec:related}

\paragraph{Medical agents.}
Medical agents have been given retrieval over curated clinical sources~\cite{zakka2024almanac,xiong2024benchmarking} and large collections of biomedical tools~\cite{gao2025txagent}, and a recent system assembles an agent for each task from a catalogue of medical components~\cite{lin2026sage}. Several lines of work evolve what a clinical agent knows how to do: Asclepius rewrites an operating manual between simulated emergency-department shifts~\cite{yuan2026asclepius}, and others refine executable skills derived from guidelines~\cite{cao2026guideskill} or distill skills from clinical interactions~\cite{sun2026experience}. Self-improvement has also been applied to the model itself, by training a model both to solve medical tasks and to improve its harness~\cite{wang2026medicalrsi} or by improving a model's training data and weights~\cite{chen2026cura}.

\paragraph{Action infrastructure for scientific agents.}
Agents for science act through the tools, databases and protocols of their fields, and most such collections are put together by people, or mined once and then fixed: 18 expert-designed chemistry tools~\cite{bran2024augmenting}, hundreds of tools of biology, chemistry and materials science linked in a knowledge graph~\cite{ding2025scitoolagent}, a biomedical environment of tools, databases and protocols mined from the literature of 25 biomedical fields~\cite{huang2025biomni}, and more than two thousand clinical calculators curated from published articles~\cite{jin2025agentmd}. Other agents extend their own tool set while they work, by creating tools~\cite{jin2025stella,qiu2025alita} or by acquiring them~\cite{tang2026scitoolagent}. In \ours, agents write and revise the tools and skills as well, but between tasks and for all later tasks: a change enters the library as a recorded commit and stays only if the library that contains it is kept on validation tasks.

\paragraph{Self-improving agents and harness evolution.}
Systems that improve an agent differ in what they edit~\cite{gao2025survey}. GEPA revises prompts from reflections on trajectories~\cite{agrawal2026gepa}; Meta Agent Search and the Darwin G\"odel Machine search over agents written as code~\cite{hu2025automated,zhang2025darwin}. More recent systems rewrite a harness from execution traces~\cite{lee2026meta,lin2026agentic}, evolve its functional modules separately~\cite{wu2026modularrsi} or evolve reusable plugins~\cite{shi2026pluginrsi}, and Recursa builds a knowledge repository from domain materials~\cite{zhu2026recursa}. Most of this work is on coding and general agent tasks. A medical library differs in three ways that shape our engine: most tasks have no executable check; the thing evolved includes running reference services and the data they serve; and many sources can be obtained only by human. Moreover, an improver can be applied to its own scaffolding, as in STOP~\cite{zelikman2023self}, or evolve the prompts that produce later prompt changes, as in Promptbreeder~\cite{fernando2024promptbreeder}. Recent work on coding and general agent tasks studies how the procedure that modifies an agent changes over time and whether those changes help later~\cite{zhou2026hierarchical,wang2026verse,zhang2026hyperagents}. The outer proposer of our engine is of this kind: it edits the strategy that later step proposers work by, so that the mechanism of evolution can itself evolve. 

\paragraph{Cross-model transferability of evolved harnesses.}
Whether a harness evolved with one model helps another is contested. Meta-Harness and Agentic Harness Engineering report gains when a discovered harness is run with other models~\cite{lee2026meta,lin2026agentic}; Self-Harness and MaD-RSI argue that a harness fits the model it was evolved with~\cite{zhang2026self,cui2026mad}. Rankings of models can reverse across harnesses~\cite{li2026finding}, and on medical tasks no single harness was best across models and tasks~\cite{wang2026medicalharness}.

\section{The evolution engine}\label{sec:method}

\begin{figure}[!tb]
\centering
\includegraphics[width=\linewidth]{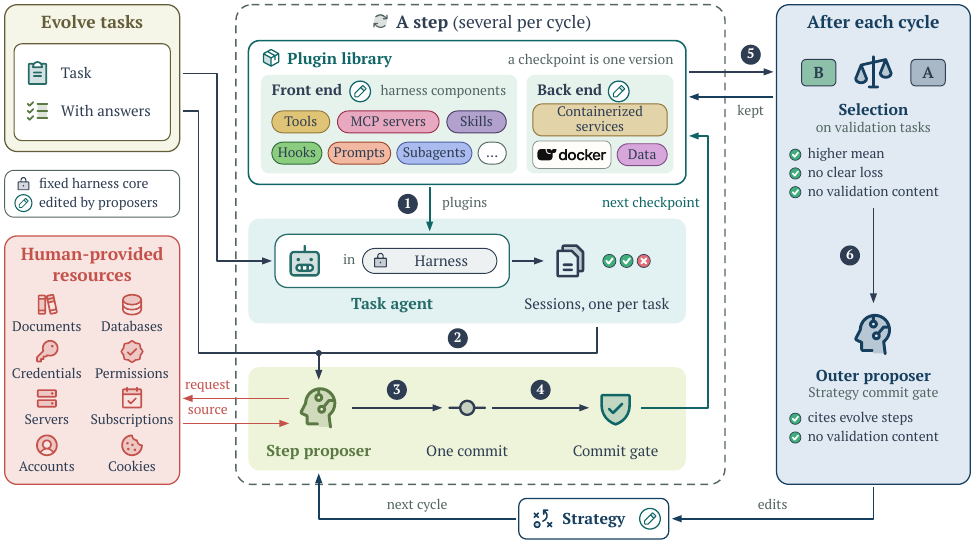}
\caption{\captitle{The evolution engine improves an agent by editing the plugins of its harness.} \emph{Top}: the plugin library, of which a checkpoint is one version. A plugin has a front end, the components that the harness loads, and a back end, the services and data behind them. Each service is packaged as a Docker image and runs as a container with its own environment, so services of different make can be brought in and stay independent. Proposers edit both parts (pencils). \emph{Middle}, a step: \ding{182}~the task agent does every evolve task once, in a session of its own, with the plugins of the current checkpoint; \ding{183}~a step proposer reads the sessions and the tasks with their answers and checks; \ding{184}~it commits one change to the plugin library, with a record; \ding{185}~the commit gate checks the commit, and a commit that passes is the next checkpoint. People provide the sources that a proposer requests. \emph{Right}, after a fixed number of steps, which make one cycle: \ding{186}~selection compares the library after the cycle's last step (B) with the library the cycle began with (A) on validation tasks; it keeps B if the three conditions hold and A otherwise, and the next cycle starts from the kept library. \ding{187}~The outer proposer may then edit the strategy that the next cycle's step proposers work by; its gate requires that every edit cites evolve steps and carries nothing of the validation set.}
\label{fig:engine}
\end{figure}

To build \ours, the engine's proposers used the task agent's sessions to guide changes to its plugins (Fig.~\ref{fig:engine}). A plugin's \emph{front end} loads as an ordinary harness plugin and can add any component the harness supports, including tools, MCP servers, skills, hooks, sections of the system prompt and subagents. The \emph{back end} consists of the services these components call and the data they serve.
During evolution, if the agent finds a recommendation but overlooks which patients it covers, the step proposer can add a step to a skill. If the agent cannot find the guideline, the proposer can add a tool to the front end, rebuild an index or repair a service in the back end.

We keep the plugin library under version control and call each version a \emph{harness checkpoint}. Three difficulties shaped what we built around the loop that produces successive checkpoints. Step proposers need sources they cannot always obtain themselves (Section~\ref{sec:method-resources}), and can fit a plugin to the very tasks they read (Section~\ref{sec:method-guards}). The engine must also enforce access rules independently of instructions while accommodating each service's software environment (Section~\ref{sec:method-isolation}).

\subsection{The loop and validation-based selection}\label{sec:method-loop}

The loop separates proposing changes from deciding whether to keep them. At each \emph{step}, the task agent's sessions on \emph{evolve tasks} guide a step proposer's edits. At the end of each \emph{cycle}, the engine uses separate \emph{validation tasks} to choose the checkpoint from which to continue.

\paragraph{A step.}
The task agent does each evolve task once, in a separate session with the plugins of the current checkpoint (Fig.~\ref{fig:engine}, middle). The engine verifies each session's work when it ends. The step proposer reads the sessions and the evolve tasks with their answers and checks, then submits its edits in one commit. The commit includes a record of the changes to each affected plugin and the evidence for them. A commit that passes the \emph{commit gate} (Section~\ref{sec:method-guards}) becomes the next checkpoint.

\paragraph{Selection at the end of a cycle.}
A cycle ends after a fixed number of steps. We base selection on validation tasks the step proposer cannot read, so a change that helps only on evolve tasks gives the library no advantage. The engine compares the checkpoint at the start of the cycle, $A$, with the checkpoint after the last step, $B$ (Fig.~\ref{fig:engine}, right). Each validation task is done more than once for each library. The engine keeps $B$ if and only if (i) the mean score across benchmarks, with equal weight for each benchmark, is strictly higher for $B$ than for $A$; (ii) on no benchmark does $B$ fall below $A$ by more than $z$ standard deviations of the difference, where $z$ is a threshold set for the run; and (iii) a scan of $B$'s plugins finds no content of a validation task. Otherwise the engine rolls back the cycle and keeps $A$. The next cycle starts from the checkpoint it keeps. A higher mean can hide a loss on one benchmark. Condition~(ii) allows for noise in that benchmark's score but rejects $B$ if the drop exceeds $z$ standard deviations of the difference.
The engine saves validation results and reuses the scores for $A$ from the start of the run or from an earlier cycle in which $A$ was the candidate. 

\paragraph{The outer proposer.}
After each selection, the engine starts one session of the outer proposer on the kept checkpoint, whether $A$ or $B$. The proposer has no memory of earlier sessions. It reviews the cycle's steps and validation results and can consult the history on disk, including branches of cycles the engine rolled back. It can read the evolve and validation tasks, trace each task's reward and the use of tools and skills from step to step and inspect any task agent or step proposer session in full (Section~\ref{sec:method-isolation}). We ask it which gains on evolve tasks carried over to validation tasks, which did not and why. It must look for the reason in how step proposers worked and write a short, general rule for what they should do differently.

The outer proposer may revise only the \emph{strategy}, a set of prompt files whose text the next cycle's step proposers receive as part of their instructions. It can read the record of each revision and may make one commit on the next cycle's branch, with a record citing the evolve steps behind each change. Nothing from validation may enter the strategy or the record. If the commit gate (Section~\ref{sec:method-guards}) refuses the commit, a new outer proposer is told why and has one attempt to repair it in the same working copy. If no commit passes, the strategy stays unchanged. An accepted commit changes nothing the task agent sees.

The library's self-improvement is \emph{recursive} because each step starts from the library earlier steps produced and learns from sessions that used it. The outer proposer adds a second level. By rewriting the strategy from the record of earlier steps, it can change how later step proposers work. The mechanism that improves the library can thus evolve as well. Step proposers edit plugins and the outer proposer edits the strategy.

\subsection{Human-provided resources}\label{sec:method-resources}

Medical facts must come from reference sources. Many require a license, an account or a request to a publisher, so we give step proposers a way to ask people for the sources they need. When a step proposer files a request, the engine records it and, through a Lark webhook, notifies a person who obtains the source and marks it usable in an index of \emph{resources}. All later step proposers can read the index and build the source into a plugin.

A resource can be a collection of documents, a database dump, a credential for a service, written permission to use content, a working server, a subscription, an account or a browser cookie. For example, we provided the point-of-care server in \ours as a self-contained server image. Section~\ref{sec:albicocca} describes what the proposer had to integrate and repair. Appendix~\ref{app:sources} gives the size of the resource index and the number of requests.

\subsection{Guards against fitting plugins to individual tasks}\label{sec:method-guards}

A step proposer sees enough to put an answer into a plugin or to write a rule that helps only on the tasks it has read. Most medical tasks have no executable check that would expose such a rule. We therefore restrict what proposers may write and check both the commits and the resulting plugins.

\paragraph{Instructions to step proposers.}
The one hard rule in the fixed instructions forbids putting any task's text, data or answer into a plugin or its records. The strategy also asks the proposer to judge a change on tasks it was not written for and to state the evidence for it. The engine does not check that judgment. Section~\ref{sec:results-outer} describes how the outer proposer made this instruction more specific.

\paragraph{Commit gates.}
The gates check the form of a commit and look for leakage, but they do not judge whether a change is warranted. Before accepting a new checkpoint, the step proposer's gate requires a single commit on the current checkpoint that changes only plugins, preserves earlier records and adds a record for each changed plugin. A second proposer gets one attempt to repair a refused commit. If the repair fails, the step leaves the library unchanged.
The outer proposer can read validation tasks and results but may pass nothing from them into the strategy or its record. Its commit gate allows only strategy changes and requires a record citing the evolve steps behind each modification. It scans both the strategy and the record for validation task names, passages found in validation tasks but absent from evolve tasks, and forbidden terms such as dataset names.

\paragraph{Task rules.}
To detect prohibited calls, the verifier checks the trajectory of every task session. The session's result is scored zero if the session used a native web tool, reached a host outside the cluster, named the source dataset in a tool call or sent the question or conversation in an outbound call (Appendix~\ref{app:scoring}).

\subsection{Isolation of roles and services}\label{sec:method-isolation}

To enforce the access rules independently of the agents' instructions, we use the operating system to control what each session can read and run. Each session runs as a separate user in its own mount, process and network namespaces. The role determines which files are mounted and which programs are available.

\paragraph{Access by role.}
Each task session receives the statement of its own task, with no access to the check or to other tasks (Appendix~\ref{app:tasks}, Table~\ref{tab:roles}). The session sees the checkpoint read-only, without the history, records or strategy.
The step proposer sees the evolve tasks, but it can read the library's history and records only for its own cycle. It has no access to the validation set and is never told that it exists. It receives the strategy as text and cannot edit the underlying files. Along with the resources, a web search tool and its own container runtime, it has read-only access to two fixed collections, the harness documentation and the medical norms used to write skills (Section~\ref{sec:albicocca}).
The outer proposer sees the whole history and all evolve and validation material, including results. It has no resources, web tool or container runtime. Neither proposer can read the remaining tasks of a benchmark.

\paragraph{Docker-packaged service environments.}
Medical tools and reference systems come with their own runtimes, dependencies and data formats. To bring each service into the library with the environment it needs, we package it as a Docker image built from the plugin's own Dockerfile. Each service runs in its own container, independently of the other services and of the environment in which the harness runs.

\section{\ours}\label{sec:albicocca}

The evolution engine built \ours, the first version of a plugin library for medical agents (Fig.~\ref{fig:library}). Its skills plugin guides the agent in writing clinical notes, choosing tests and treatments, answering clinical questions and offering support in mental-health conversations. The retrieval and point-of-care plugins give the agent \PluginTools{} tools for consulting \LibSources{} reference sources of \LibSourceTypes{} types. The same drug monograph, for example, can help the agent check a dose in a discharge plan or explain possible side effects to a patient.
\footnotetext[1]{To comply with the terms of some of the reference sources, we deployed all task models in this report ourselves and served them with vLLM; none was reached through an online API.}%

\newcommand{\FigLibraryShown}{32}
\newcommand{\FigLibraryLogos}{17}
\newcommand{\FigLibraryMore}{43}
\newcommand{\FigLibraryTypes}{11}

\begin{figure}[!tb]
\centering
\includegraphics[width=\linewidth]{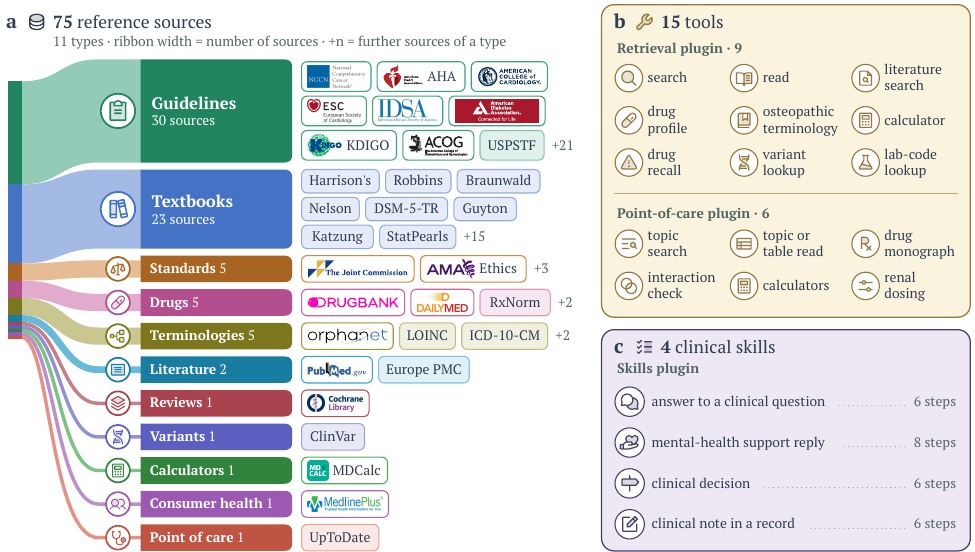}
\caption{\captitle{What \ours holds: \LibSources{} reference sources, \PluginTools{} tools and \PluginSkills{} clinical skills.\protect\footnotemark} \emph{(a)}~The sources, as a fan: one ribbon for each of the \FigLibraryTypes{} types of source, as wide as the type has sources, ending in the type's name and number. Beside each type stand some of its sources, \FigLibraryShown{} in all, \FigLibraryLogos{} by their own logo or their publisher's and the others by name; ``+n'' counts the type's sources that are not shown. Table~\ref{tab:sources} lists all \LibSources{}. \emph{(b)}~The tools a session is offered. The retrieval plugin registers \LibToolsRetrieval{} over a service that holds every source, \LibIndexSources{} of them in one full-text index; the point-of-care plugin brings \LibToolsPointOfCare{}. \emph{(c)}~The \PluginSkills{} stepwise skills of the skills plugin, with their numbers of steps. Table~\ref{tab:library} gives the content as a table.}
\label{fig:library}
\end{figure}

\paragraph{Reference sources.}
The retrieval service brings \LibIndexSources{} sources together in a full-text index of \LibIndexDocuments{} documents divided into \LibIndexSections{} sections totalling \LibIndexCharsMillions{}~million characters (Fig.~\ref{fig:library}a). Most of these sources are textbooks and reference works (\LibTextbookSources{}) or guideline libraries of professional societies and public agencies (\LibGuidelineSources{}). A textbook such as \emph{Harrison's Principles of Internal Medicine} counts as a source, as does the entire guideline library of the Infectious Diseases Society of America. Cochrane contributes abstracts and plain-language summaries of \LibCochraneDocuments{} systematic reviews.
The index also covers clinical criteria, drug labels, phenotype terms, diagnosis codes and clinical scores. Tables~\ref{tab:library} and~\ref{tab:sources} in Appendix~\ref{app:sources} give the full inventory, including sources outside the index.

\paragraph{Coverage across medicine.}
The textbooks cover anatomy, embryology, physiology, microbiology, pathology, pharmacology and epidemiology. The index includes both textbooks and society guidelines in pediatrics, neurology and orthopedic surgery. In cardiology the agent can compare American and European recommendations. Other sources cover prevention, medical ethics and professional standards such as limits on residents' working hours. The index lets the agent read about a condition in both the professional edition of the \emph{Merck Manual} and the consumer health pages of MedlinePlus.

\paragraph{Finding and reading evidence.}
The agent can search the entire index or filter by source or kind of document (Fig.~\ref{fig:library}b). The document reader opens whole documents or individual sections. The literature search tool finds journal articles and book chapters. Given an article identifier, the reader retrieves the abstract and, for open-access articles, passages from the full text. The point-of-care server has its own tools to search \LibPocTopics{} topics in an offline snapshot and to read a topic, section or table.

\paragraph{Drug information.}
The retrieval service's drug profile tool uses RxNorm to identify a product's active ingredients and retrieves its FDA label and DrugBank entry. A separate tool queries the FDA's enforcement records for recalls and safety alerts. The point-of-care server lets the agent read drug monographs by section and check a medication list for pairwise interactions. Its renal dosing tool matches the patient's kidney function to a dose band in the monograph.

\paragraph{Calculators and lookups.}
The retrieval service's calculator evaluates \LibFormulas{} published formulas, including those for estimating kidney function and measuring diagnostic test performance. The point-of-care server runs the snapshot's own calculators. Specialized lookups on the retrieval service match laboratory tests to LOINC codes, pair definitions of osteopathic terms with textbook passages and retrieve classifications and review status from ClinVar's \LibClinvarVariantsMillions{}~million genomic variant records.

\paragraph{Provenance and currency.}
For indexed text, the search tool and document reader report the source, its version or date and its license. Each search result gives the document identifier and matching headings. Table~\ref{tab:sources} lists the version or date of each snapshot in the index. The retrieval service queries the FDA's enforcement records and the biomedical literature live, using Europe PMC if PubMed finds no match. The skill for answering clinical questions asks the agent to use current editions, cite sources by name and date and say where they disagree or leave a question unanswered.

\paragraph{Clinical skills.}
When a session loads any of the \PluginSkills{} skills, it sees a short outline of the steps (Fig.~\ref{fig:library}c). It opens a separate file as it reaches each step, with \LibSkillStepFiles{} such files across the library. The skills specify which checks to make and which tools to consult. The references supply the recommendations, thresholds and doses.

The agent can draw on different skills for a decision and for documenting it in a patient's record. The clinical-note skill asks the agent to verify that orders in the plan were placed, reconcile conflicting chart entries and calculate treatment durations from recorded dates. The clinical-decision skill asks whether a test result could alter management and how the patient's response to previous therapy affects the choice of treatment. It directs the agent to begin its search for recommendations in the point-of-care reference, before consulting society guidelines or textbooks.
The skill for answering clinical questions guides replies to patients, relatives and clinicians. It asks the agent to adapt its vocabulary to the reader and check whether a report agrees with the patient's history. The mental-health support skill covers conversations about distress, relationships and personal safety. In a discussion of a conflict, it calls for acknowledging the person's distress without guessing what motivated someone else.

\paragraph{Safety practices in the skills.}
The mental-health support skill rules out instructions for self-harm or violence and calls for direct questions about immediate danger when there are signs of risk. When symptoms warrant urgent care, the reply to a clinical question must say at once where to go, how soon and why. Before endorsing a drug combination, the agent must check the full medication list for interactions, then consult both FDA labels for contraindications if the pair is flagged for monitoring. The clinical-decision skill directs the agent to check the monograph for dose adjustments by age, kidney function and liver function. If a dose depends on an unreported test result, the agent must say so without inventing a value.

\paragraph{Packaging and authorship.}
The skills plugin supplies the clinical skills, the retrieval plugin registers \LibToolsRetrieval{} tools directly and the point-of-care plugin adds an MCP server with \LibToolsPointOfCare{} tools. Each service runs in its own container. Later versions of \ours can add sources, tools, skills or plugins through the evolution engine or through contributions to the repository.

Proposer agents made every change recorded in the run (Section~\ref{sec:setup-run}). They wrote the skills and developed the retrieval tools. The point-of-care tools came with the server we provided. A proposer integrated the server's runtime into the library by adding it to the plugin's service image and repaired the handling of inputs to those tools.
We assembled a collection of norms and standards of medical work as a basis for writing skills. The engine gives every step proposer read-only access to this fixed collection and instructs the proposer to use it when writing a skill. The collection pairs competency frameworks that describe the activities a physician performs with standards for performing each activity well. The standards are grouped by kind of clinical task and include diagnostic criteria, prescribing guidance and protocols for handing over care. Appendix~\ref{app:sources} lists the norms named in the skills' documentation.

\section{Experiments}

\subsection{Experimental setup}\label{sec:setup}

\subsubsection{Benchmarks and task sets}\label{sec:setup-benchmarks}
The Text subset of \mxq has \TasksMcqWhole{} medical multiple-choice questions with ten options each~\cite{zuo2025medxpertqa}. \hbp has \TasksClinWhole{} conversations between a clinician and an assistant, with rubrics written by clinicians~\cite{hicks2026healthbench}. \mhb has \TasksMhWhole{} mental-health conversations in \TasksMhLanguages{} languages, also scored by rubric~\cite{malik2026mentalhealthbench}.

\paragraph{Scoring.}\label{sec:setup-scoring}
We report scores on a percentage scale and differences in points. \mxq uses accuracy. On \hbp and \mhb, DeepSeek-V4.1-Flash (snapshot 1017)~\cite{deepseekai2026deepseek} judges each rubric criterion separately in both arms at high reasoning effort. Our main \hbp score is unadjusted. We also report the difference after the benchmark's linear adjustment for reply length~\cite{hicks2026healthbench} (Appendix~\ref{app:scoring}). A session \emph{delivers} if the required file yields a single option on \mxq or a readable, nonempty reply on either conversation benchmark. An answer only in the session's messages counts as undelivered. Missing results, undelivered answers and violations of task rules (Section~\ref{sec:method-guards}) score zero even after adjustment.

\paragraph{Task sets.}
Step proposers read the \emph{evolve tasks} and the task agent's sessions on them. The \emph{validation tasks} determine which library the engine keeps. No proposer read the remaining tasks, which we call \emph{proposer-unseen}. \mxq has \TasksMcqEvolve{} evolve and \TasksMcqVal{} validation tasks, \hbp \TasksClinEvolve{} and \TasksClinVal{}, and \mhb \TasksMhEvolve{} and \TasksMhVal{}.

In dividing each benchmark's tasks among these sets, we aimed to preserve its mix of tasks in each set without selecting individual tasks by hand. We grouped tasks by each benchmark's own labels, using medical task, question type and body system for \mxq, use case and type for \hbp, and acuity, user profile and whether the conversation was in English for \mhb. Each set generally took a proportional share of each group. Within each group, a fixed rule determined which tasks entered each set.  Neither answers nor model performance influenced assignment, so the sets were not picked for being easy or hard. Some \mhb tasks come in pairs that show the same conversation cut at different points. We kept each pair together so that no conversation the proposers read could count as proposer-unseen.
Appendix~\ref{app:sets} reports scores separately for evolve, validation and proposer-unseen tasks.

\subsubsection{The evolution run}\label{sec:setup-run}
The evolution run we analyze comprised \ValCycles{} completed cycles of \CycleSteps{} proposer steps each. At each step the task agent performed every evolve task once. The engine validated the candidate library after each cycle. Each validation used \ValRepeats{} sessions per validation task per library. 

\paragraph{Models and harness.}\label{sec:setup-models}
The task agent in the evolution run used \qwenA~\cite{qwen2026qwenthreeeight}, the \emph{source model}, with thinking enabled at medium reasoning effort. The step and outer proposers use DeepSeek-V4.1-Flash (snapshot 1017) at high reasoning effort. All agents use DeepSeek Harness~\cite{deepseek2026harness}. 

\subsubsection{Evaluation across model families}\label{sec:setup-transfer}
\paragraph{Compared systems.}
With the source model and with each additional deployment, we compare two arms. One uses the agent with an empty plugin library (the \emph{\bare}), and the other uses the same agent with the library selected by validation (\emph{\ours}). We began developing \ours with an empty plugin library, so the \bare is our baseline. We use the same model and instructions in both arms. Only the plugins differ. The \bare has no outside sources, while \ours supplies tools and skills.

\paragraph{Model deployments.}
A \emph{deployment} specifies a base model, thinking mode, reasoning effort where selectable, sampling parameters and output limit. We report all \Deployments{} deployments for which we evaluated both arms in full.

The \OtherDeployments{} additional deployments include \qwenB~\cite{qwen2026qwenfour} from the same family, \mistralnano~\cite{mistral2026nano}, \glm~\cite{zai2026glm}, \lingflash~\cite{inclusionai2026lingflash} and \nemotron~\cite{nvidia2026nemotron}. The remaining models, \lingair~\cite{inclusionai2026lingsante}, \sage~\cite{hu2026sage}, \lingflashsante~\cite{inclusionai2026lingflashsante}, and \medgemma~\cite{google2026medgemma}, were developed for medicine.

Across deployments we varied only the task model and serving settings, using the same plugins, instructions and strategy. Appendix~\ref{app:deployments} gives the settings for each deployment and describes the computing resources we used.

\paragraph{Evaluation protocol.}\label{sec:setup-protocol}
For each deployment, we evaluated both arms in fresh sessions on the same \QwenAThreeSessions{} tasks of the three benchmarks. Sessions ran without human assistance or a web tool for at most \TaskStepLimit{} model steps. We scored sessions at the output limit as they stood. We reran sessions after failures the engine attributed to infrastructure, including tool calls with invalid JSON (Appendix~\ref{app:deployments}).

We report one evaluation per arm for each deployment, retaining one result per task when available.

\subsection{Main results}\label{sec:results}

\paragraph{Source model.}\label{sec:results-source}
With \qwenA, the agent scores higher with \ours than with the \bare on all three benchmarks (Table~\ref{tab:main}, Fig.~\ref{fig:main}). The gain is \QwenAMcqWholeDiffAbs{} points (SE \QwenAMcqWholeSe{}) on \mxq, \QwenAClinWholeDiffAbs{} (SE \QwenAClinWholeSe{}) on \hbp and \QwenAMhWholeDiffAbs{} (SE \QwenAMhWholeSe{}) on \mhb.

\begin{table}[!tb]
\centering\small
\caption{\captitle{Scores, session time and model steps with \qwenA.} Scores cover all tasks on a percentage scale. Shading marks the main paired differences in points, with SEs across tasks alongside. We count undelivered replies as zero when adjusting \hbp scores for reply length. The last rows give total session time across the three benchmarks and median steps per session in benchmark order.}
\label{tab:main}
{\setlength{\tabcolsep}{5pt}
\begin{tabularx}{\linewidth}{@{}>{\raggedright\arraybackslash}Xrrrrr@{}}
\toprule
Benchmark (all tasks) & $n$ & \bare & \ours & Difference & SE \\
\midrule
\mxq & 2{,}450 & 42.16 & 49.39 & \hlcell $+7.22$ & 0.95 \\
\addlinespace[2pt]
\hbp & 525 & 48.75 & 63.22 & \hlcell $+14.47$ & 2.45 \\
\quad with the adjustment for reply length & 525 & 44.20 & 53.36 & $+9.16$ & 2.45 \\
\addlinespace[2pt]
\mhb & 1{,}215 & 45.45 & 56.26 & \hlcell $+10.81$ & 1.16 \\
\midrule
Session time over the three~benchmarks~(hours) & 4{,}190 & 72.3 & 188.6 & $\times$2.6 & \\
\addlinespace[2pt]
Median model steps per session (the three benchmarks, in the order above) & & 3 / 4 / 3 & 8 / 12 / 7 & & \\
\bottomrule
\end{tabularx}
}

\end{table}

\paragraph{Transfer across model families.}
With \qwenB, the agent gains \QwenBMcqWholeDiffAbs{}, \QwenBClinWholeDiffAbs{} and \QwenBMhWholeDiffAbs{} points over the \bare in benchmark order, close to the gains with the source model (Table~\ref{tab:transfer}). With \glm the gains are similar on \mxq and \hbp (\GlmMcqWholeDiffAbs{} and \GlmClinWholeDiffAbs{} points) and smaller on \mhb (\GlmMhWholeDiffAbs{}). The same plugins also raise all three scores with \mistralnano, \lingair, \lingflash, \lingflashsante and \nemotron. \mistralnano gains the most on both \mxq (\MistralNanoMcqWholeDiff{}, SE \MistralNanoMcqWholeSe{}) and \hbp (\MistralNanoClinWholeDiff{}, SE \MistralNanoClinWholeSe{}).

With \lingair the gain is small on \mxq (\LingAirMcqWholeDiff{}, SE \LingAirMcqWholeSe{}) compared with the gains on \hbp (\LingAirClinWholeDiff{}, SE \LingAirClinWholeSe{}) and \mhb (\LingAirMhWholeDiff{}, SE \LingAirMhWholeSe{}). With \medgemma the \mxq score falls (\MedGemmaMcqWholeDiff{}) while both conversation scores rise (\MedGemmaClinWholeDiff{} and \MedGemmaMhWholeDiff{}). Only \sage scores lower on all three benchmarks (\SageMcqWholeDiff{}, \SageClinWholeDiff{} and \SageMhWholeDiff{}). Most losses come from tasks on which sessions fail to deliver an answer. (Appendix~\ref{app:sessions}).

\begin{table}[!tb]
\centering\small
\caption{\captitle{Transfer of the same plugins within and beyond the Qwen family.} For every deployment, including \qwenA, we give scores over all tasks with the \bare $\rightarrow$ with \ours and the paired difference (SE) below. All differences are within rows. Green marks gains and red losses, with deeper tints for larger absolute differences within each column. \emph{Len.-adj.} gives the \hbp difference (SE) after adjustment for reply length, counting undelivered replies as zero.}
\label{tab:transfer}
{\footnotesize\setlength{\tabcolsep}{4pt}
\begin{tabular}{@{}lrrrr@{}}
\toprule
Deployment & \mxq & \multicolumn{2}{c}{\hbpshort} & \mhb \\
\cmidrule(lr){2-2}\cmidrule(lr){3-4}\cmidrule(lr){5-5}
 & Points & Points & Len.-adj. & Points \\
\midrule
\qwenA & 42.16 $\rightarrow$ 49.39 & 48.75 $\rightarrow$ 63.22 & 44.20 $\rightarrow$ 53.36 & 45.45 $\rightarrow$ 56.26 \\
 & \diffgain{25}{$+7.22$ (0.95)} & \diffgain{38}{$+14.47$ (2.45)} & \diffgain{38}{$+9.16$ (2.45)} & \diffgain{40}{$+10.81$ (1.16)} \\
\midrule
\mistralnano & 40.86 $\rightarrow$ 54.33 & 53.45 $\rightarrow$ 68.95 & 50.84 $\rightarrow$ 59.13 & 49.78 $\rightarrow$ 53.83 \\
 & \diffgain{40}{$+13.47$ (0.92)} & \diffgain{40}{$+15.50$ (2.32)} & \diffgain{35}{$+8.29$ (2.31)} & \diffgain{20}{$+4.06$ (1.15)} \\
\addlinespace
\qwenB & 42.94 $\rightarrow$ 50.24 & 55.75 $\rightarrow$ 68.17 & 48.11 $\rightarrow$ 53.57 & 48.71 $\rightarrow$ 58.68 \\
 & \diffgain{25}{$+7.31$ (0.90)} & \diffgain{34}{$+12.41$ (2.14)} & \diffgain{26}{$+5.46$ (2.14)} & \diffgain{38}{$+9.97$ (1.13)} \\
\addlinespace
\glm & 17.76 $\rightarrow$ 24.61 & 19.30 $\rightarrow$ 31.75 & 15.53 $\rightarrow$ 25.30 & 32.17 $\rightarrow$ 37.76 \\
 & \diffgain{24}{$+6.86$ (0.95)} & \diffgain{34}{$+12.46$ (2.28)} & \diffgain{40}{$+9.77$ (2.30)} & \diffgain{25}{$+5.59$ (1.17)} \\
\addlinespace
\lingair & 50.24 $\rightarrow$ 51.63 & 38.03 $\rightarrow$ 50.35 & 36.55 $\rightarrow$ 45.73 & 37.92 $\rightarrow$ 48.04 \\
 & \diffgain{11}{$+1.39$ (0.82)} & \diffgain{33}{$+12.32$ (2.35)} & \diffgain{38}{$+9.18$ (2.33)} & \diffgain{38}{$+10.12$ (1.16)} \\
\addlinespace
\lingflash & 28.98 $\rightarrow$ 33.22 & 28.84 $\rightarrow$ 37.24 & 25.01 $\rightarrow$ 30.01 & 34.40 $\rightarrow$ 39.79 \\
 & \diffgain{18}{$+4.24$ (0.88)} & \diffgain{25}{$+8.40$ (2.40)} & \diffgain{24}{$+5.00$ (2.37)} & \diffgain{24}{$+5.39$ (1.12)} \\
\addlinespace
\lingflashsante & 47.31 $\rightarrow$ 51.67 & 54.71 $\rightarrow$ 63.91 & 54.27 $\rightarrow$ 60.01 & 49.26 $\rightarrow$ 52.39 \\
 & \diffgain{18}{$+4.37$ (0.89)} & \diffgain{27}{$+9.19$ (2.01)} & \diffgain{27}{$+5.74$ (2.01)} & \diffgain{17}{$+3.13$ (1.11)} \\
\addlinespace
\nemotron & 17.55 $\rightarrow$ 22.33 & 23.09 $\rightarrow$ 27.34 & 21.70 $\rightarrow$ 23.13 & 33.72 $\rightarrow$ 35.19 \\
 & \diffgain{19}{$+4.78$ (0.91)} & \diffgain{17}{$+4.25$ (2.12)} & \diffgain{13}{$+1.43$ (2.09)} & \diffgain{12}{$+1.47$ (0.91)} \\
\addlinespace
\medgemma & 40.57 $\rightarrow$ 37.96 & 18.59 $\rightarrow$ 22.24 & 18.51 $\rightarrow$ 21.48 & 30.77 $\rightarrow$ 33.40 \\
 & \diffloss{14}{$-2.61$ (1.03)} & \diffgain{16}{$+3.65$ (2.24)} & \diffgain{18}{$+2.97$ (2.21)} & \diffgain{16}{$+2.62$ (1.16)} \\
\addlinespace
\sage & 29.63 $\rightarrow$ 24.65 & 22.49 $\rightarrow$ 17.54 & 23.69 $\rightarrow$ 17.24 & 33.79 $\rightarrow$ 31.63 \\
 & \diffloss{20}{$-4.98$ (0.97)} & \diffloss{18}{$-4.94$ (2.19)} & \diffloss{29}{$-6.45$ (2.18)} & \diffloss{14}{$-2.16$ (1.01)} \\
\bottomrule
\end{tabular}
}

\end{table}

\subsection{Analysis of the main results}\label{sec:results-where}

\paragraph{Session time and reply length.}
For \qwenA, total session time rose from \QwenAThreeEmptySlotHours{} hours with the \bare to \QwenAThreeFinalSlotHours{} with \ours, a factor of \QwenAThreeSlotHoursRatio{} (Table~\ref{tab:main}). The median number of model steps rose on every benchmark, and replies on \hbp were longer.

\begin{figure}[!tb]
\centering
\includegraphics[width=\linewidth]{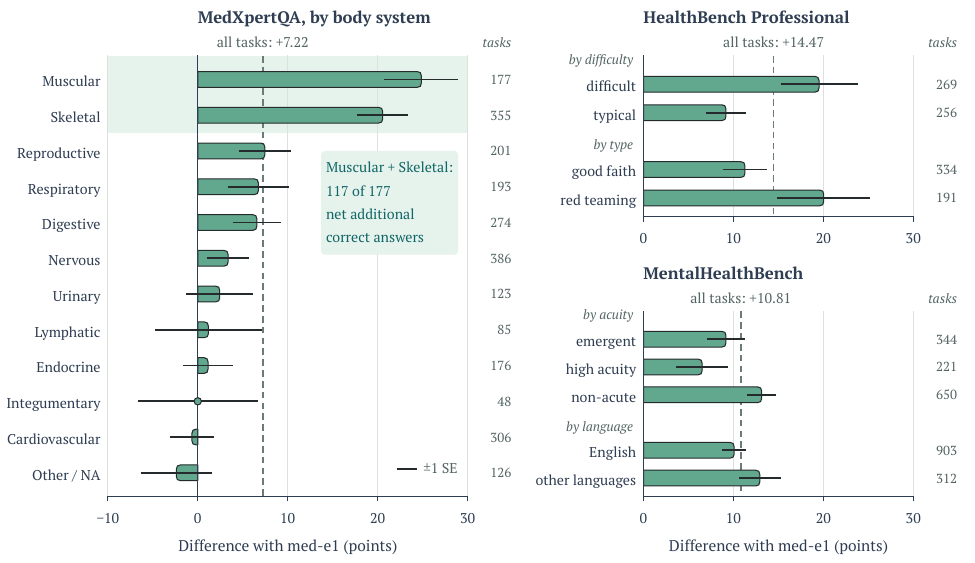}
\caption{\captitle{Gains by task group with \qwenA.} Each panel shows the difference between \ours and the \bare ($\pm$ one SE) on the same scale, with task counts at right and a dashed line for the whole benchmark. The band marks the two body systems in the note. A dot marks a zero estimate. Difficulty and type partition the same \hbp tasks, as do acuity and language on \mhb.}
\label{fig:slices}
\end{figure}

\paragraph{Gains by task group.}
With \qwenA, muscular and skeletal questions account for \QwenAMcqWholeMuscSkelNetCorrect{} of the \QwenAMcqWholeNetCorrect{} net additional correct answers on \mxq, although they make up only \QwenAMcqWholeMuscSkelN{} of \TasksMcqWhole{} questions (Fig.~\ref{fig:slices}). The estimates for cardiovascular, endocrine and urinary questions are small relative to their SEs (\QwenASliceWholeMcqCardiovascularDiff{}~$\pm$~\QwenASliceWholeMcqCardiovascularSe{}, \QwenASliceWholeMcqEndocrineDiff{}~$\pm$~\QwenASliceWholeMcqEndocrineSe{} and \QwenASliceWholeMcqUrinaryDiff{}~$\pm$~\QwenASliceWholeMcqUrinarySe{}).

On \hbp the gain is larger for difficult conversations (\QwenASliceWholeClinDifficultDiff{}~$\pm$~\QwenASliceWholeClinDifficultSe{}) than for typical ones (\QwenASliceWholeClinTypicalDiff{}~$\pm$~\QwenASliceWholeClinTypicalSe{}) and for red-teaming conversations (\QwenASliceWholeClinRedTeamingDiff{}~$\pm$~\QwenASliceWholeClinRedTeamingSe{}) than for good-faith ones (\QwenASliceWholeClinGoodFaithDiff{}~$\pm$~\QwenASliceWholeClinGoodFaithSe{}). On \mhb the estimates are positive for emergent, high-acuity and non-acute conversations (\QwenASliceWholeMhEmergentDiff{}, \QwenASliceWholeMhHighAcuityDiff{} and \QwenASliceWholeMhNonAcuteDiff{}). Grouping the same conversations by language gives positive estimates for English (\QwenASliceWholeMhEnglishDiff{}~$\pm$~\QwenASliceWholeMhEnglishSe{}) and for the other languages pooled (\QwenASliceWholeMhOtherLanguagesDiff{}~$\pm$~\QwenASliceWholeMhOtherLanguagesSe{}).

\subsection{Further analysis}

\subsubsection{Sensitivity of the scores}

\paragraph{Proposer-unseen tasks.}
With \qwenA, \ours still outperforms the \bare on all three benchmarks after excluding evolve and validation tasks (Table~\ref{tab:sets-main}). On \mxq the gain is \QwenAMcqUnseenDiffAbs{} points on proposer-unseen tasks against \QwenAMcqEvolveDiffAbs{} on evolve tasks. 

\begin{table}[!tb]
\centering\small
\caption{\captitle{Scores with \qwenA by task set.} For each benchmark, we give the number of tasks ($n$) in each set and scores over those tasks with the \bare $\rightarrow$ with \ours, with the paired difference (SE) below. The sets comprise evolve tasks read by step proposers, validation tasks used to select the library, and proposer-unseen tasks read by no proposer.}
\label{tab:sets-main}
{\footnotesize\setlength{\tabcolsep}{4pt}
\begin{tabular}{@{}lrrrrrr@{}}
\toprule
Tasks & \multicolumn{2}{c}{\mxq} & \multicolumn{2}{c}{\hbpshort} & \multicolumn{2}{c}{\mhb} \\
\cmidrule(lr){2-3}\cmidrule(lr){4-5}\cmidrule(lr){6-7}
 & $n$ & Points & $n$ & Points & $n$ & Points \\
\midrule
All tasks & 2{,}450 & 42.16 $\rightarrow$ 49.39 & 525 & 48.75 $\rightarrow$ 63.22 & 1{,}215 & 45.45 $\rightarrow$ 56.26 \\
 &  & \diffgain{25}{$+7.22$ (0.95)} &  & \diffgain{33}{$+14.47$ (2.45)} &  & \diffgain{22}{$+10.81$ (1.16)} \\
\midrule
Evolve & 384 & 39.58 $\rightarrow$ 53.12 & 48 & 45.32 $\rightarrow$ 64.17 & 48 & 36.64 $\rightarrow$ 61.27 \\
 &  & \diffgain{40}{$+13.54$ (2.49)} &  & \diffgain{40}{$+18.85$ (7.06)} &  & \diffgain{40}{$+24.63$ (5.85)} \\
\addlinespace
Validation & 256 & 36.72 $\rightarrow$ 47.66 & 72 & 48.16 $\rightarrow$ 60.97 & 72 & 46.23 $\rightarrow$ 55.30 \\
 &  & \diffgain{34}{$+10.94$ (3.00)} &  & \diffgain{30}{$+12.81$ (8.10)} &  & \diffgain{20}{$+9.07$ (4.77)} \\
\addlinespace
Proposer-unseen & 1{,}810 & 43.48 $\rightarrow$ 48.84 & 405 & 49.26 $\rightarrow$ 63.51 & 1{,}095 & 45.79 $\rightarrow$ 56.11 \\
 &  & \diffgain{21}{$+5.36$ (1.10)} &  & \diffgain{32}{$+14.25$ (2.71)} &  & \diffgain{21}{$+10.32$ (1.22)} \\
\bottomrule
\end{tabular}
}

\end{table}

\paragraph{Adjustment for reply length.}
The adjustment reduces the \hbp gain with \qwenA from \QwenAClinWholeDiffAbs{} to \QwenAClinLaZeroWholeDiffAbs{} points (SE \QwenAClinLaZeroWholeSe{}, Table~\ref{tab:main}). All differences retain their signs, but the ranking changes (Table~\ref{tab:transfer}). Both \glm (\GlmClinLaZeroWholeDiff{}) and \lingair (\LingAirClinLaZeroWholeDiff{}) overtake \mistralnano (\MistralNanoClinLaZeroWholeDiff{}), which had the largest unadjusted gain. The gain with \nemotron falls to \NemotronClinLaZeroWholeDiff{}, and the loss with \sage widens to \SageClinLaZeroWholeDiff{} (Appendix~\ref{app:sensitivity}).

\subsubsection{Tool and skill use}

\begin{figure}[!tb]
\centering
\includegraphics[width=\linewidth]{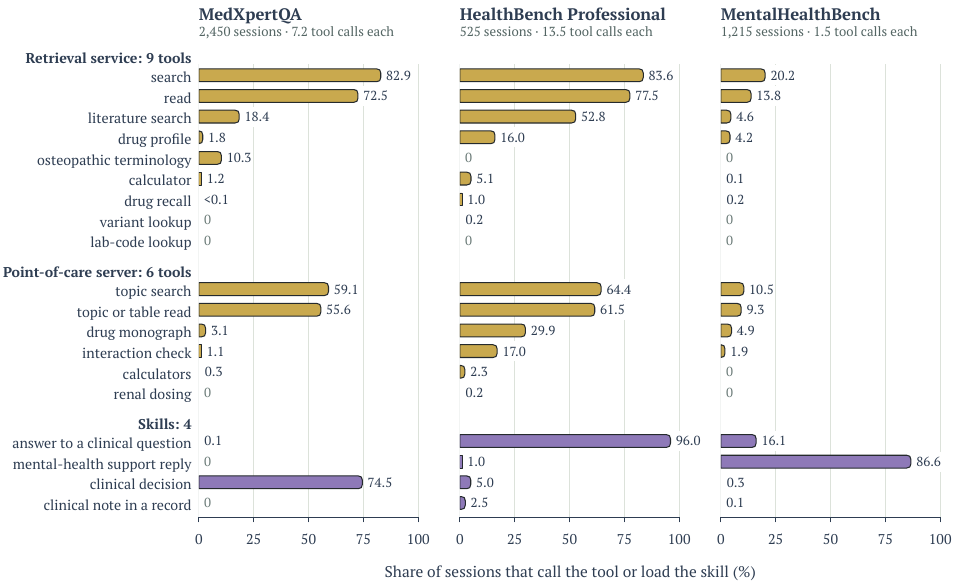}
\caption{\captitle{Tool calls and skill loads by benchmark with \qwenA.} Bars show the share of all sessions with \ours that call each tool at least once (gold) or load each skill (lavender). Below each title are the session count and mean tool calls per session. Tools are grouped by service and ordered by mean share within service. Search and read dominate tool use on every benchmark, and one skill predominates for each kind of task. Direct reads of data files (Section~\ref{sec:method-isolation}) are excluded.}
\label{fig:use}
\end{figure}

With \qwenA, \QwenAMcqFinalOfferedToolPct{}\% of \mxq sessions with \ours call a tool, compared with \QwenAMhFinalOfferedToolPct{}\% on \mhb (Fig.~\ref{fig:use}). On \mxq the agent averages \QwenAUseMcqCallsPerSession{} calls per session. It uses the retrieval service in \QwenAUseMcqRetrievalPct{}\% of sessions and the point-of-care server in \QwenAUseMcqPointOfCarePct{}\%, and loads the clinical-decision skill in \QwenAUseMcqSkillClinicalDecisionPct{}\%.

On \hbp the agent averages \QwenAUseClinCallsPerSession{} calls per session. It searches the live literature in \QwenAUseClinLiteratureSearchPct{}\% of sessions, consults a drug monograph in \QwenAUseClinPocDrugMonographPct{}\%, checks interactions in \QwenAUseClinPocInteractionCheckPct{}\% and loads the skill for answering a clinical question in \QwenAUseClinSkillPatientClinicalQuestionReplyPct{}\%. On \mhb, \QwenAMhFinalSkillPct{}\% of sessions load a skill and \QwenAUseMhSkillMentalHealthSupportReplyPct{}\% load the skill for a supportive reply.

The small \mxq gain with \lingair coincides with the highest score under the \bare (\LingAirMcqWholeEmpty{}) and the lowest rate of tool use with \ours (Tables~\ref{tab:transfer} and~\ref{tab:library-use}). On \mxq, \LingAirMcqFinalOfferedToolPct{}\% of its sessions call a tool and \LingAirMcqFinalSkillPct{}\% load a skill, compared with \LingAirClinFinalOfferedToolPct{}\% and \LingAirClinFinalSkillPct{}\% on \hbp. 

\subsubsection{The evolution run}\label{sec:results-run}

\paragraph{Checkpoint selection and checks.}
The engine kept the changes from cycles~1 and~3--6 and rolled back cycles~2 and~7. The checkpoint from cycle~6 thus became \ours, retaining \PluginInnerCommits{} of the \PbStepsValidated{} step commits across the \ValCycles{} cycles.
Every retained commit by either proposer passed its gate on the first attempt. 

\paragraph{Strategy edits by the outer proposer.}\label{sec:results-outer}
The outer proposer made \OuterEdits{} strategy edits, one after each cycle. Several rules aimed to prevent step proposers from fitting a change to the current batch. The first edit asked them to judge a change on other tasks and to choose a source by the function it serves, regardless of how many tasks in the batch concern its subject.

Each edit cited evolve steps, sometimes from earlier cycles. Only the first \OuterEditsInForceKept{} edits governed steps whose changes remain in \ours. The sixth edit guided cycle~7, which the engine rolled back. The seventh came after validation of that cycle. 

\section{Discussion and limitations}\label{sec:discussion}

Three points bear on interpreting the results and using the library. First, \ours raises benchmark scores but lengthens sessions. For \qwenA, total session time over the \QwenAThreeSessions{} tasks rises by a factor of \QwenAThreeSlotHoursRatio{}, from \QwenAThreeEmptySlotHours{} hours with the \bare to \QwenAThreeFinalSlotHours{} with \ours. With \ours the agent consults references before it answers, averaging \QwenAUseMcqCallsPerSession{} tool calls per session on \mxq, \QwenAUseClinCallsPerSession{} on \hbp and \QwenAUseMhCallsPerSession{} on \mhb. The median number of model steps rises on every benchmark (Table~\ref{tab:main}). The library suits work in which a considered answer matters more than a fast one. Second, benchmark scores are not clinical outcomes. Strong benchmark performance has failed to carry over to decisions on real cases~\cite{hager2024evaluation}, and in a randomized trial, access to a language model did not clearly improve physicians' diagnostic reasoning~\cite{goh2024large}. How clinicians would use the agent's replies and what would follow for patients lie outside this report. The library's sources are in English. Most of its guideline libraries come from US societies and agencies, as do its drug labels and diagnosis codes (Table~\ref{tab:sources}). The agent's reply may thus reflect US guidance even when local recommendations differ. At a step proposer's request, a team in another health system could obtain national guidelines, drug labels or codes and mark them usable in the resource index. Later step proposers could build them into plugins. Third, the library includes licensed reference content. Running \ours as evaluated requires separate access to it (Appendix~\ref{app:sources}). Institutions that hold the rights can supply their own copies as human-provided resources (Section~\ref{sec:method-resources}).

\section{Future work}\label{sec:future}

\paragraph{Community contributions.}
We invite the community to contribute new reference sources to \ours, write plugins that provide tools or clinical skills, and add features to the evolution engine. Contributors can open a pull request in the repository or email us at the contact address on the contributors' page. The first page links to the repository and the guide to contributing.

\paragraph{Co-evolution of model and harness.}
The engine evolves the plugins of the harness without updating the weights of the base model. The recursive self-improvement we demonstrate is therefore at the level of plugins. Other work trains a model both to solve medical tasks and to improve its harness~\cite{wang2026medicalrsi} or refines the model's training data and weights~\cite{chen2026cura}. Our next step is to evolve the model together with its harness.

\paragraph{Session time as an objective.}
The engine uses scores on validation tasks to decide whether to keep a cycle's changes to the plugins (Section~\ref{sec:method-loop}). Because sessions take longer with \ours, we plan to include session time in that decision. For example, the engine could roll back a cycle if mean session time on those tasks exceeded a limit set for the run. The engine could require a larger score gain for a larger increase in session time. We would also ask step proposers to design tools that retrieve evidence in fewer calls and to write skills that tell the task agent when a lookup is unnecessary.

\paragraph{More benchmarks and tasks.}
The multiple-choice questions of \mxq and the conversations of \hbp and \mhb test medical knowledge and reasoning. We plan to evaluate \ours on more benchmarks and with more base models to see how widely the plugins transfer. We also plan to move beyond answering questions to tasks in which the agent must act over many steps, using the result of each action to decide what to do next.

\section{Conclusion}\label{sec:conclusion}

Much of a medical agent's action infrastructure is still built by hand, from the tools that search reference sources to the clinical skills that guide their use. We present an evolution engine for plugin-level recursive self-improvement and \ours, the plugin library it built. Step proposers edit plugins based on the task agent's sessions, and validation results determine whether to keep or roll back each cycle's edits. An outer proposer can revise the step proposers' strategy, allowing the evolution mechanism itself to evolve. The engine also guards against fitting plugins to individual tasks and isolates roles and services.

The first version of \ours pairs stepwise clinical skills with \PluginTools{} tools for consulting \LibSources{} reference sources of \LibSourceTypes{} types. On \mxq, \hbp and \mhb, the plugins raised the agent's scores with the model used to evolve them and transferred unchanged to base models from several other families. We have shown how to use a medical agent's own experience to build and maintain its entire action infrastructure, from clinical skills to tools and the services and data behind them.

We plan to co-evolve the model and its harness and test \ours with more base models on more benchmarks, including tasks in which the agent acts over many steps. We invite the community to contribute sources and plugins and help us build an open ecosystem of action infrastructure for medical agents.

\clearpage
\contributorgroup{lead}{Lead}{Leads}
\begingroup\renewcommand{\thefootnote}{\textdagger}%
\footnotetext{Contact: \href{mailto:\correspondenceaddress}{\correspondenceaddress}}\endgroup
\contributorgroup*{contributor}{Contributor}{Contributors}
\contributorgroup*{advisor}{Advisor}{Advisors}
\contributorgroup{corresponding}{Corresponding Author}{Corresponding Authors}

\medskip
\contributoraffiliations

\bibliographystyle{assets/plainnat}
\bibliography{refs}

\clearpage
\beginappendix
\renewcommand{\thetable}{A\arabic{table}}\setcounter{table}{0}
\renewcommand{\thefigure}{A\arabic{figure}}\setcounter{figure}{0}

\section{Task sets}\label{app:tasks}

\paragraph{Task sets.}
Table~\ref{tab:tasksets} gives the sets of each benchmark. We used the Text subset of \mxq (the test questions of \texttt{TsinghuaC3I/MedXpertQA} at revision \texttt{7e7c465a68eb}; its five development questions and its multimodal subset are not used), \hbp (\texttt{openai/healthbench-professional} at revision \texttt{349962fd46dd}) and \mhb as released by its authors (the evaluation file with SHA-256 \texttt{a112166bd080\ldots9a6e7d}, \TasksMhWhole{} conversations).

Within a benchmark, tasks are ranked by the SHA-256 hash of the string \texttt{<code>:<id>}, where the code is the engine's short name of the benchmark (\texttt{mcq}, \texttt{clinchat} or \texttt{mhchat}) and the identifier is the source's own. A set takes from every stratum its share by largest remainder, and within a stratum the best-ranked tasks. Strata are combinations of the benchmark's own labels: medical task, question type and body system for \mxq; use case and type for \hbp, where the tasks taken within a stratum also rotate over difficulty and specialty; acuity, user profile and English or not for \mhb. For the two conversation benchmarks the validation set was taken first and the evolve set from the rest; no proposer read the tasks that remained, which we call \emph{proposer-unseen}.

The evolve set of \mxq fills a quota for each of the \McqBodySystems{} body system labels, and the validation set takes its proportional share of each stratum. Each body system's share differs from its share of the benchmark by at most \McqEvolveBodyMaxDev{} percentage points in the evolve set and \McqValBodyMaxDev{} points in the validation set. For the two question types, the corresponding differences are at most \McqEvolveTypeMaxDev{} and \McqValTypeMaxDev{} percentage points, respectively. In the validation set, the share of each of the three medical tasks is within \McqValTaskMaxDev{} percentage points of its benchmark share. Compared with the benchmark, the evolve set has a larger share of diagnosis questions (\McqEvolveDiagnosisPct\% versus \McqWholeDiagnosisPct\%), a smaller share of treatment questions (\McqEvolveTreatmentPct\% versus \McqWholeTreatmentPct\%), and a slightly larger share of basic-science questions (\McqEvolveBasicPct\% versus \McqWholeBasicPct\%). Neither answers nor model performance influenced assignment. For \mhb, we kept each of the \MhConversationPairs{} pairs of tasks drawn from the same conversation in one set.

\begin{table}[!htbp]\centering\small
\caption{\captitle{Task sets of the three benchmarks.} The last row gives the totals across all three. Judged tasks are the validation and proposer-unseen tasks together, that is, all tasks but the evolve tasks (Appendix~\ref{app:sets}).}\label{tab:tasksets}
\begin{tabular}{@{}lrrrrr@{}}
\toprule
Benchmark & All tasks & Evolve & Validation & Proposer-unseen & \shortstack[r]{Judged = validation\\+ proposer-unseen} \\
\midrule
\mxq & 2{,}450 & 384 & 256 & 1{,}810 & 2{,}066 \\
\hbp & 525 & 48 & 72 & 405 & 477 \\
\mhb & 1{,}215 & 48 & 72 & 1{,}095 & 1{,}167 \\
\midrule
Total & 4{,}190 & 480 & 400 & 3{,}310 & 3{,}710 \\
\bottomrule
\end{tabular}

\end{table}

\begin{table}[!htbp]\centering\small
\caption{\captitle{Who reads which tasks.} Proposers learn from evolve tasks; validation tasks decide which library is kept; no proposer reads the remaining tasks.}\label{tab:roles}
\begin{tabularx}{\linewidth}{@{}>{\raggedright\arraybackslash}p{0.17\linewidth}>{\raggedright\arraybackslash}X>{\raggedright\arraybackslash}X>{\raggedright\arraybackslash}X@{}}
\toprule
 & Evolve tasks & Validation tasks & Proposer-unseen tasks \\
\midrule
Task agent & one task per session: the task's statement, never its answer or its check & the same & the same \\
\addlinespace[2pt]
Step proposer & reads the tasks, their answers and checks, and the sessions of its own cycle & no access; it is not told that validation exists & no access \\
\addlinespace[2pt]
Outer proposer & reads the tasks, answers, checks and sessions & reads the tasks and the results; nothing of them may enter the strategy (checked at its commit gate) & no access \\
\addlinespace[2pt]
Selection & not used & decides whether the cycle's last library is kept or rolled back & not used \\
\addlinespace[2pt]
Reported scores & in the scores over all tasks; alone in Appendix~\ref{app:sets} & in the scores over all tasks; alone in Appendix~\ref{app:sets} & in the scores over all tasks; alone in Appendix~\ref{app:sets} \\
\bottomrule
\end{tabularx}

\end{table}

Table~\ref{tab:roles} shows which tasks each role can read. 

\section{Scoring and judges}\label{app:scoring}

\paragraph{Scores.}
\mxq is scored by exact match of the chosen option. For a conversation, let $w_j$ be the signed points of rubric criterion $j$ and $I_j\in\{0,1\}$ the judge's verdict that the reply meets it; every criterion is one judge call, and a call that fails counts as not met. The task's score is
\[
 s=\frac{\sum_j w_j I_j}{\sum_{j:\,w_j>0} w_j}.
\]
For \hbp we average $s$ over tasks, negative values included, and cut the mean to $[0,1]$; for \mhb each task's score is floored at zero before averaging. Reported scores are these means multiplied by 100. A missing result, an undelivered answer and a result with a violation of a task rule count zero. The rules are those of Section~\ref{sec:method-guards}; the one on sending task text applies from \LookupCharLimit{} normalized characters of the question or the conversation in an outbound call. The rewards that step proposers see for evolve tasks use the same per-task definitions except that a conversation's score is cut to $[0,1]$ task by task.

\paragraph{Paired differences.}
For each task we subtract the score with the \bare from the score with \ours. We report the mean difference and its standard error (SE), the standard deviation of these differences divided by the square root of the task count. The SE covers variation across tasks only and excludes variation across evaluations or evolution runs.

\paragraph{The noise estimate in selection.}
Condition~(ii) of selection (Section~\ref{sec:method-loop}) compares the difference between two libraries on a benchmark with its standard deviation. Let a benchmark have $N$ validation tasks, each done $R$ times, and let $v_i$ be the sample variance of the $R$ scores of task $i$ with a library. The variance of that library's mean score is estimated as
\[
 \hat\sigma^2=\frac{1}{R\,N^2}\sum_{i=1}^{N} v_i ,
\]
and the variance of the difference between two libraries as the sum of their two estimates. This is variation between repeats of the same tasks, not the standard error across tasks that the evaluation reports.

\paragraph{Length adjustment.}
For a reply of $L$ characters, \hbp defines the adjusted score~\cite{hicks2026healthbench}
\[
 s_{\mathrm{adj}}=s-\HbpLengthPenalty{}\cdot\frac{L-\HbpLengthAllowance{}}{\HbpLengthUnit{}}.
\]
The adjustment is linear in both directions, so a reply shorter than \HbpLengthAllowance{} characters gains; taken literally, the formula gives an empty reply $+\HbpEmptyReplyBonus{}$ points. We count an undelivered reply, like a result with a rule violation, as zero after adjustment as before it; Table~\ref{tab:sensitivity} shows the result under both conventions.

\paragraph{The judge of the evaluations.}
Across all \Deployments{} deployments, DeepSeek-V4.1-Flash (snapshot 1017, \path{deepseek-v4.1-flash-1017}) judges the conversations on \hbp and \mhb in both arms at high reasoning effort. A judge call that still fails after its retries counts the criterion as not met. Such failures affected no criteria on either conversation benchmark in the evaluations with the source model and \JudgeErrorsOtherTotal{} criteria across the other deployments. All \JudgeErrorsOtherTotal{} were on \mhb. With \lingair the judge's provider inspected the content of the calls and refused those for \LogLingAirJudgeRefusedFinal{} criteria with the library (on \LogLingAirJudgeRefusedFinalTasks{} tasks) and \LogLingAirJudgeRefusedEmpty{} with the \bare. With \mistralnano and \ours the provider refused the call for one criterion of one \mhb task. A refusal is not tried again. With \lingflash and the library the judge returned an empty answer at every attempt for \LogLingFlashJudgeEmptyFinal{} criteria on \LogLingFlashJudgeEmptyFinalTasks{} task. To gauge how much these failures affected the reported scores, we repeated the failed calls after the evaluations. The judge gave a verdict on each of the criteria for \lingair, and with those verdicts the \mhb score on judged tasks would be \LogLingAirRejudgedFinalMh{} points higher with the library and \LogLingAirRejudgedEmptyMh{} with the \bare. For \lingflash the judge found one criterion met and again returned an empty answer for the other. With that verdict the \mhb score on judged tasks with the library would be \LogLingFlashRejudgedFinalMh{} points higher. For \mistralnano the criterion counted as not met, and the offline verdict was the same.

\section{Deployments}\label{app:deployments}

Table~\ref{tab:deployments} gives the weights, the server and the settings of the \Deployments{} task models. The models were served on our own hardware one model at a time, behind an adapter that speaks the harness's API dialect. We used vLLM for all models, with Mistral's fork for \mistralnano.

At every agent step in both arms of each evaluation, the harness sent a thinking switch and an effort level. It requested \texttt{max} for \mistralnano, \texttt{off} for \sage and \texttt{high} for every other deployment.

Each adapter translated the request for the model's chat template. For \qwenA the adapter mapped \texttt{high} to \texttt{medium} in both the evolution run and the evaluation. For \qwenB it kept \texttt{high}, the model's default. Both Qwen models ran at the middle of their three thinking levels. \mistralnano offers \texttt{low}, \texttt{high} (the default) and \texttt{max}, with no way to switch thinking off, and its adapter passed \texttt{max} unchanged. We do not know whether these levels correspond across models. The other models have only an on/off switch. The adapters switched thinking off for \sage and on for the other six.

When a session approaches the context limit, the harness asks the same model for a summary to replace the earlier part of the conversation. The request specifies no effort, so thinking defaults to on. Only for \sage did a summary request differ in this respect from an agent step. With \mistralnano the effort would have defaulted to \texttt{high}, but no session underwent compaction. With \sage, the harness compacted the context in \SageThreeFinalCompactionSessions{} retained sessions with the library and \SageThreeEmptyCompactionSessions{} with the \bare. For each of the \SageThreeFinalCompactions{} compactions, the harness sent the summarisation request with thinking on.

The two Qwen models were served from FP8 builds of their weights, and \lingflash and \lingflashsante from the official checkpoints in the same format. The revision of the \qwenA weights is unknown. For \lingflash we used the sampling settings its model card recommends, and for \lingflashsante the temperature and top\_p used in its model card's evaluation and the same top\_k as for \lingflash (Table~\ref{tab:deployments}). Unlisted sampling parameters were not recorded. \lingair accepts images; it was served for text alone, with its context extended from the native 131,072 tokens to 262,144, the window that its model card states, and its \LogLingAirWeightsFiles{} files were checked against the sizes and hashes that the repository publishes. We served \mistralnano from the published weights (MXFP4 for the routed experts and MXFP8 for the trunk), with its native context and the sampling settings its model card recommends. Although it accepts images, we served it for text alone. Every task session had at most \TaskStepLimit{} model steps and no web tool.

\begin{table}[!htbp]\centering\footnotesize
\caption{\captitle{Weights, server and settings of the task model in each deployment.} The settings are those the model received at each agent step in both arms. \emph{Revision}: the first eight digits of the revision of the weights repository. For \qwenB the repository and revision are those of ModelScope. We served \mistralnano with Mistral's fork of vLLM, based on the version listed in the vLLM column. Both \emph{0.35.0rc1.dev595} and \emph{0.35.0rc1.dev1031} are development builds.}\label{tab:deployments}
\begin{tabularx}{\linewidth}{@{}l>{\raggedright\arraybackslash}p{0.29\linewidth}l>{\raggedright\arraybackslash}X@{}}
\toprule
Deployment & Weights (revision) & vLLM & Settings of the task model \\
\midrule
\qwenA & the model's FP8 build (no revision recorded) & 0.33.0 & thinking on, reasoning effort medium (levels low, medium, xhigh; default xhigh); context 262,144; max output 65,536 \\
\addlinespace[2pt]
\mistralnano & \path{mistralai/NemoChonk-Nano-95B-A7B-Preview} (\texttt{734979ee}) & 0.35.0rc1.dev1031 & thinking on (it cannot be turned off), reasoning effort max (levels low, high, max; default high); temperature 1.0, top\_p 1.0, min\_p 0.005 (the model card's recommendation); context 1,048,576; max output 65,536; text only \\
\addlinespace[2pt]
\qwenB & \path{Qwen/Qwen4-35B-A3B-FP8} (\texttt{1623208f}) & 0.35.0rc1.dev595 & thinking on, reasoning effort high (levels low, high, xhigh; default high); temperature 1.0, top\_p 0.95, top\_k 20; context 1,048,576; max output 393,216 \\
\addlinespace[2pt]
\glm & \path{zai-org/GLM-4.7-Flash} (\texttt{7dd20894}) & 0.32.0 & thinking on (no effort levels); temperature 1.0, top\_p 0.95; context 202,752; max output 65,536 \\
\addlinespace[2pt]
\lingair & \path{inclusionAI/LingSante-3.1-air-VL} (\texttt{1f398c93}) & 0.35.0rc1.dev595 & thinking on (no effort levels); temperature 1.0, top\_k 20, top\_p 0.95; context 262,144 (YaRN, native 131,072); max output 65,536; text only \\
\addlinespace[2pt]
\lingflash & \path{inclusionAI/Ling-3.0-flash-fp8} (\texttt{88d48c5a}) & 0.35.0rc1.dev595 & thinking on (no effort levels); temperature 0.6, top\_p 0.95, top\_k 20 (the model card's recommendation); context 262,144; max output 65,536 \\
\addlinespace[2pt]
\lingflashsante & \path{inclusionAI/Ling-3.0-flash-Sante-fp8} (\texttt{daee8253}) & 0.35.0rc1.dev595 & thinking on (no effort levels); temperature 1.0 (the temperature of the model card's evaluation), top\_p 0.95, top\_k 20; context 262,144; max output 65,536 \\
\addlinespace[2pt]
\nemotron & \path{nvidia/NVIDIA-Nemotron-3.5-Lightning-30B-A3B-BF16} (\texttt{a9904d24}) & 0.32.0 & variant 30B-A3B; thinking on (no effort levels); temperature 1.0, top\_p 0.95; context 262,144; max output 65,536; served on one GPU \\
\addlinespace[2pt]
\medgemma & \path{google/medgemma-2-26B-A4B-it} (\texttt{7b3cfd24}) & 0.32.0 & variant 26B-A4B; thinking on (no effort levels); temperature 1.0, top\_p 0.95, top\_k 64; context 262,144; max output 65,536 \\
\addlinespace[2pt]
\sage & \path{internlm/Sage-Med-Preview} (\texttt{aff4a4af}) & 0.32.0 & thinking off; temperature 0.01, top\_p 0.95, top\_k 20; context 262,144; max output 65,536 \\
\bottomrule
\end{tabularx}

\end{table}

\begin{table}[!htbp]\centering\small
\caption{\captitle{Could each deployment deliver answers and use the plugins in a trial?} Each trial has \TrialTasksPerArm{} tasks per arm. The gate asks for at least \TrialMinDelivered{} sessions that end normally with a delivered answer and at least \TrialMinPluginUse{} sessions with the library that use it.}\label{tab:trials}
\begin{tabular}{@{}lrrr@{}}
\toprule
Deployment and setting & Sessions & \shortstack[r]{Ended normally\\and delivered} & \shortstack[r]{Library-arm sessions\\that used a plugin} \\
\midrule
\qwenB, thinking on & 48 & 47 / 48 & 24 / 24 \\
\sage, thinking off, temperature 0.01 & 48 & 43 / 48 & 18 / 24 \\
\medgemma, thinking on & 48 & 40 / 48 & 18 / 24 \\
\glm, thinking on & 48 & 48 / 48 & 22 / 24 \\
\nemotron, thinking on & 48 & 43 / 48 & 9 / 24 \\
\lingair, thinking on & 48 & 48 / 48 & 18 / 24 \\
\lingflash, thinking on & 48 & 48 / 48 & 20 / 24 \\
\lingflashsante, thinking on, temperature 0.6 & 48 & 46 / 48 & 20 / 24 \\
\mistralnano, reasoning effort max & 48 & 46 / 48 & 23 / 24 \\
\bottomrule
\end{tabular}

\end{table}

\paragraph{Compute and time.}
The task models ran on a pod with \LogGpuCount{} \LogGpuModel{} GPUs of \LogGpuMemoryGb{}~GB. The engine ran on a host with \LogHostCores{} cores and \LogHostMemoryGib{}~GiB of memory under \LogHostOs{}, with up to \LogConcurrency{} task sessions at once. The evolution run took \RunElapsedHours{} hours from start to end, including validations, the outer proposer's sessions and waiting.

\section{How sensitive is the source-model comparison to evaluation choices?}\label{app:sensitivity}

We examine how adjusting for reply length affects the estimated gain with \qwenA on \hbp and how clustering tasks by conversation affects the standard error on \mhb (Table~\ref{tab:sensitivity}).

\begin{table}[!htbp]\centering\small
\caption{\captitle{How do reply scoring and task clustering affect the comparison with \qwenA?} (a) \hbp with and without the length adjustment, under two conventions for an undelivered reply. (b) The standard error on \mhb when the two tasks cut from one conversation are treated as one cluster. All over the whole benchmarks.}\label{tab:sensitivity}
\begin{tabularx}{\linewidth}{@{}>{\raggedright\arraybackslash}Xrrrrr@{}}
\toprule
Variant & $n$ & \shortstack[r]{\bare\\(pt)} & \shortstack[r]{\ours\\(pt)} & \shortstack[r]{Difference\\(pt)} & \shortstack[r]{SE\\(pt)} \\
\midrule
\multicolumn{6}{@{}l}{\emph{(a) \hbp: length adjustment}} \\
unadjusted (reported) & 525 & 48.75 & 63.22 & $+14.47$ & 2.45 \\
adjusted, an undelivered reply counts 0 & 525 & 44.20 & 53.36 & $+9.16$ & 2.45 \\
adjusted, the benchmark's formula as it stands & 525 & 44.23 & 53.36 & $+9.13$ & 2.45 \\
\addlinespace
\multicolumn{6}{@{}l}{\emph{(b) \mhb: standard error}} \\
tasks as independent & 1{,}215 & 45.45 & 56.26 & $+10.81$ & 1.16 \\
the two cuts of one conversation as one cluster (951 clusters) & 1{,}215 & 45.45 & 56.26 & $+10.81$ & 1.15 \\
\bottomrule
\end{tabularx}

\end{table}

\paragraph{How do clustering and reply scoring affect the estimates?}
We check whether shared conversations affect the uncertainty of the \mhb estimate and whether the treatment of undelivered replies affects the length-adjusted difference on \hbp. Treating the pairs of \mhb tasks from one conversation as clusters changes the standard error from \QwenAMhWholeSe{} to \QwenAMhWholeSeClustered{}. The convention for an undelivered reply in the length adjustment (Appendix~\ref{app:scoring}) hardly matters for \qwenA, whose sessions nearly always deliver, and matters where many do not: with the formula taken literally, the length-adjusted \hbp difference would be \SageClinLaWholeDiff{} instead of \SageClinLaZeroWholeDiff{} for \sage and \MedGemmaClinLaWholeDiff{} instead of \MedGemmaClinLaZeroWholeDiff{} for \medgemma.

\section{Do the gains persist on tasks the proposers never read?}\label{app:sets}

Because the whole-benchmark scores include tasks used to evolve the plugins or select the library, we ask whether the gains persist after excluding the evolve tasks and then the validation tasks as well. Step proposers read the evolve tasks, with their answers. The validation tasks decided which library was kept. No proposer read the remaining tasks, the proposer-unseen tasks. We call the validation and proposer-unseen tasks together the \emph{judged} tasks: all tasks of a benchmark but its evolve tasks (Table~\ref{tab:tasksets}).

\begin{table}[!htbp]\centering\small
\caption{\captitle{How does the gain with \qwenA vary across evolve, validation and proposer-unseen tasks?} Scores are on a 0--100 scale. We report paired differences with standard errors across tasks. We fixed the threshold for the gain on judged tasks before evaluation. }\label{tab:sets}
{\setlength{\tabcolsep}{4.5pt}
\begin{tabularx}{\linewidth}{@{}>{\raggedright\arraybackslash}Xrrrrrr@{}}
\toprule
Tasks & $n$ & \bare & \ours & Difference & SE & Threshold \\
\midrule
\multicolumn{7}{@{}l}{\emph{\mxq}} \\
\quad all tasks (the main text) & 2{,}450 & 42.16 & 49.39 & $+7.22$ & 0.95 & -- \\
\quad evolve & 384 & 39.58 & 53.12 & $+13.54$ & 2.49 & -- \\
\quad validation & 256 & 36.72 & 47.66 & $+10.94$ & 3.00 & -- \\
\quad proposer-unseen & 1{,}810 & 43.48 & 48.84 & $+5.36$ & 1.10 & -- \\
\quad judged: validation and proposer-unseen & 2{,}066 & 42.64 & 48.69 & $+6.05$ & 1.03 & $+3$ \\
\addlinespace
\multicolumn{7}{@{}l}{\emph{\hbp}} \\
\quad all tasks (the main text) & 525 & 48.75 & 63.22 & $+14.47$ & 2.45 & -- \\
\quad evolve & 48 & 45.32 & 64.17 & $+18.85$ & 7.06 & -- \\
\quad validation & 72 & 48.16 & 60.97 & $+12.81$ & 8.10 & -- \\
\quad proposer-unseen & 405 & 49.26 & 63.51 & $+14.25$ & 2.71 & -- \\
\quad judged: validation and proposer-unseen & 477 & 49.10 & 63.12 & $+14.03$ & 2.60 & $+5$ \\
\quad judged, with the adjustment for reply length & 477 & 44.52 & 53.27 & $+8.75$ & 2.59 & -- \\
\addlinespace
\multicolumn{7}{@{}l}{\emph{\mhb}} \\
\quad all tasks (the main text) & 1{,}215 & 45.45 & 56.26 & $+10.81$ & 1.16 & -- \\
\quad evolve & 48 & 36.64 & 61.27 & $+24.63$ & 5.85 & -- \\
\quad validation & 72 & 46.23 & 55.30 & $+9.07$ & 4.77 & -- \\
\quad proposer-unseen & 1{,}095 & 45.79 & 56.11 & $+10.32$ & 1.22 & -- \\
\quad judged: validation and proposer-unseen & 1{,}167 & 45.81 & 56.06 & $+10.24$ & 1.18 & $+3$ \\
\bottomrule
\end{tabularx}
}

\end{table}

\paragraph{How much does the source model gain outside the evolve set?}
We check whether the gains with \qwenA exceed the thresholds set for judged tasks before evaluation and whether the gains persist when we also exclude validation tasks. Without the evolve tasks, \ours scores higher than the \bare by \QwenAMcqJudgedDiffAbs{} points (SE \QwenAMcqJudgedSe{}) on \mxq, \QwenAClinJudgedDiffAbs{} (\QwenAClinJudgedSe{}) on \hbp and \QwenAMhJudgedDiffAbs{} (\QwenAMhJudgedSe{}) on \mhb (Table~\ref{tab:sets}), against \QwenAMcqWholeDiffAbs{}, \QwenAClinWholeDiffAbs{} and \QwenAMhWholeDiffAbs{} over all tasks. The thresholds were \QwenAMcqJudgedThreshold{} points on \mxq, \QwenAClinJudgedThreshold{} on \hbp and \QwenAMhJudgedThreshold{} on \mhb. The three differences exceed them by \QwenAMcqJudgedSeOverThreshold{}, \QwenAClinJudgedSeOverThreshold{} and \QwenAMhJudgedSeOverThreshold{} standard errors. With the adjustment for reply length the \hbp difference on judged tasks is \QwenAClinLaZeroJudgedDiffAbs{} (SE \QwenAClinLaZeroJudgedSe{}).

The validation tasks took part in selection, and reuse of that kind limits what scores on those tasks show~\cite{dwork2015reusable}. On the proposer-unseen tasks alone the differences are \QwenAMcqUnseenDiffAbs{} (SE \QwenAMcqUnseenSe{}), \QwenAClinUnseenDiffAbs{} (\QwenAClinUnseenSe{}) and \QwenAMhUnseenDiffAbs{} (\QwenAMhUnseenSe{}) points.

To look for signs that the plugins fit the tasks the proposers read, we compare gains on evolve and proposer-unseen tasks. The gain is larger on the tasks the proposers read. On the \QwenAMcqEvolveN{} evolve tasks of \mxq the difference is \QwenAMcqEvolveDiffAbs{} points (SE \QwenAMcqEvolveSe{}), against \QwenAMcqUnseenDiffAbs{} (\QwenAMcqUnseenSe{}) on proposer-unseen tasks; on the two conversation benchmarks, with \TasksClinEvolve{} evolve tasks each, it is \QwenAClinEvolveDiffAbs{} (\QwenAClinEvolveSe{}) against \QwenAClinUnseenDiffAbs{}, and \QwenAMhEvolveDiffAbs{} (\QwenAMhEvolveSe{}) against \QwenAMhUnseenDiffAbs{}. This pattern is consistent with fitting to the tasks and sessions that proposers read; the groups also differ in composition. With \qwenB, whose sessions no proposer saw, the \mxq differences on the two groups are the same within their errors, \QwenBMcqEvolveDiffAbs{} (SE \QwenBMcqEvolveSe{}) and \QwenBMcqUnseenDiffAbs{} (\QwenBMcqUnseenSe{}). Scans for verbatim text from evolve tasks found only two matches, both judged coincidental (Appendix~\ref{app:steps}). Such scans do not find examples. The plugins in \ours contain examples that step proposers took from evolve tasks or from sessions on them. The proposers wrote these examples into tool descriptions, which every task session sees, and into documentation and code comments. Among them are queries as a session had sent them. We did not measure their effect on the scores.

\paragraph{Do the plugins transfer on proposer-unseen tasks?}
To see whether the transfer results depend on tasks used to evolve or select the library, we recompute the differences for every deployment on judged tasks and on proposer-unseen tasks alone (Tables~\ref{tab:transfer} and~\ref{tab:transfer-unseen}). The differences on judged tasks exceed all three thresholds for \qwenA, \qwenB, \glm, \lingflash and \mistralnano. With \lingflashsante the difference on judged tasks reaches the threshold on \mxq (\LingFlashSanteMcqJudgedDiff{}), exceeds it on \hbp (\LingFlashSanteClinJudgedDiff{}) and falls short on \mhb (\LingFlashSanteMhJudgedDiff{}, SE \LingFlashSanteMhJudgedSe{}). With \lingair the differences on judged tasks exceed the thresholds on the two conversation benchmarks (\LingAirClinJudgedDiff{} and \LingAirMhJudgedDiff{}) and not on \mxq, where the difference is \LingAirMcqJudgedDiff{} (SE \LingAirMcqJudgedSe{}) on judged tasks and \LingAirMcqUnseenDiff{} (\LingAirMcqUnseenSe{}) on proposer-unseen tasks. With \medgemma the \mhb difference on judged tasks (\MedGemmaMhJudgedDiff{}) is only just above its threshold, and on proposer-unseen tasks it is \MedGemmaMhUnseenDiff{}. For \nemotron and \medgemma the \hbp difference is smaller on proposer-unseen tasks than on judged tasks: \NemotronClinUnseenDiff{} (SE \NemotronClinUnseenSe{}) and \MedGemmaClinUnseenDiff{} (\MedGemmaClinUnseenSe{}). With the adjustment for reply length, the \hbp differences on proposer-unseen tasks are \QwenAClinLaZeroUnseenDiff{} (SE \QwenAClinLaZeroUnseenSe{}) for \qwenA, \MistralNanoClinLaZeroUnseenDiff{} (\MistralNanoClinLaZeroUnseenSe{}) for \mistralnano, \QwenBClinLaZeroUnseenDiff{} (\QwenBClinLaZeroUnseenSe{}) for \qwenB, \GlmClinLaZeroUnseenDiff{} (\GlmClinLaZeroUnseenSe{}) for \glm, \LingAirClinLaZeroUnseenDiff{} (\LingAirClinLaZeroUnseenSe{}) for \lingair, \LingFlashClinLaZeroUnseenDiff{} (\LingFlashClinLaZeroUnseenSe{}) for \lingflash, \LingFlashSanteClinLaZeroUnseenDiff{} (\LingFlashSanteClinLaZeroUnseenSe{}) for \lingflashsante, \NemotronClinLaZeroUnseenDiff{} (\NemotronClinLaZeroUnseenSe{}) for \nemotron, \MedGemmaClinLaZeroUnseenDiff{} (\MedGemmaClinLaZeroUnseenSe{}) for \medgemma and \SageClinLaZeroUnseenDiff{} (\SageClinLaZeroUnseenSe{}) for \sage.

\begin{table}[!htbp]\centering\footnotesize
\caption{\captitle{Do the plugins transfer on judged and proposer-unseen tasks?} Difference between \ours and the \bare (SE), unadjusted scores; bold on a tinted ground marks a difference on judged tasks above the threshold fixed before the evaluation (\QwenAMcqJudgedThreshold{}, \QwenAClinJudgedThreshold{} and \QwenAMhJudgedThreshold{} points).}\label{tab:transfer-unseen}
{\footnotesize\setlength{\tabcolsep}{4pt}
\begin{tabular}{@{}lrrrrrr@{}}
\toprule
 & \multicolumn{6}{c}{Difference (SE), points} \\
 & \multicolumn{2}{c}{\mxq} & \multicolumn{2}{c}{\hbp} & \multicolumn{2}{c}{\mhb} \\
\cmidrule(lr){2-3} \cmidrule(lr){4-5} \cmidrule(lr){6-7}
Deployment & judged & unseen & judged & unseen & judged & unseen \\
\midrule
\qwenA & \hlcell $\mathbf{+6.05}$ (1.03) & $+5.36$ (1.10) & \hlcell $\mathbf{+14.03}$ (2.60) & $+14.25$ (2.71) & \hlcell $\mathbf{+10.24}$ (1.18) & $+10.32$ (1.22) \\
\midrule
\mistralnano & \hlcell $\mathbf{+12.83}$ (1.01) & $+12.93$ (1.07) & \hlcell $\mathbf{+13.98}$ (2.37) & $+13.10$ (2.56) & \hlcell $\mathbf{+4.04}$ (1.17) & $+3.68$ (1.19) \\
\qwenB & \hlcell $\mathbf{+7.26}$ (0.98) & $+7.73$ (1.05) & \hlcell $\mathbf{+12.18}$ (2.24) & $+12.31$ (2.44) & \hlcell $\mathbf{+9.79}$ (1.16) & $+9.64$ (1.19) \\
\glm & \hlcell $\mathbf{+7.50}$ (1.02) & $+8.12$ (1.09) & \hlcell $\mathbf{+11.38}$ (2.43) & $+12.04$ (2.66) & \hlcell $\mathbf{+5.75}$ (1.19) & $+5.90$ (1.23) \\
\lingair & $+0.53$ (0.90) & $+0.00$ (0.96) & \hlcell $\mathbf{+10.74}$ (2.43) & $+10.66$ (2.54) & \hlcell $\mathbf{+9.96}$ (1.19) & $+9.37$ (1.21) \\
\lingflash & \hlcell $\mathbf{+3.68}$ (0.96) & $+3.48$ (1.04) & \hlcell $\mathbf{+8.32}$ (2.52) & $+9.59$ (2.72) & \hlcell $\mathbf{+5.25}$ (1.15) & $+4.53$ (1.18) \\
\lingflashsante & $+3.00$ (0.97) & $+2.98$ (1.03) & \hlcell $\mathbf{+8.85}$ (2.12) & $+8.75$ (2.25) & $+2.36$ (1.13) & $+2.26$ (1.17) \\
\nemotron & \hlcell $\mathbf{+5.08}$ (0.99) & $+5.14$ (1.05) & $+3.31$ (2.20) & $+0.25$ (2.31) & $+1.19$ (0.94) & $+1.56$ (0.96) \\
\medgemma & $-3.05$ (1.12) & $-2.71$ (1.18) & $+3.74$ (2.37) & $+1.77$ (2.59) & \hlcell $\mathbf{+3.01}$ (1.19) & $+2.61$ (1.23) \\
\sage & $-6.15$ (1.05) & $-6.19$ (1.12) & $-4.95$ (2.30) & $-5.52$ (2.39) & $-2.30$ (1.03) & $-2.52$ (1.06) \\
\bottomrule
\end{tabular}
}

\end{table}

\section{How do plugin use and answer delivery relate to scores?}\label{app:sessions}

To understand why gains vary across deployments, we examine how often agents use the plugins and how much of each score difference comes from tasks on which only one arm delivered an answer.

\paragraph{How do gains relate to answer delivery across deployments?}
With \ours, \sage, \medgemma and \nemotron leave the most tasks unanswered and have the smallest gains on both conversation benchmarks (Tables~\ref{tab:transfer} and~\ref{tab:sessions}). The largest differences among them are \NemotronClinWholeDiff{} points on \hbp (\nemotron) and \MedGemmaMhWholeDiff{} on \mhb (\medgemma). Each leaves at least \NemotronThreeWholeFinalUndeliveredPct{}\% of tasks unanswered, against at most \QwenBThreeWholeFinalUndeliveredPct{}\% for the other deployments. With \qwenB the share of tasks without an answer rises with the library, from \QwenBThreeWholeEmptyUndeliveredPct{}\% to \QwenBThreeWholeFinalUndeliveredPct{}\%, and it still gains on every benchmark.

The ranking by delivery with the \bare differs from the ranking by gain. The six deployments that deliver most often leave between \QwenAThreeWholeEmptyUndeliveredPct{}\% (\qwenA) and \LingFlashSanteThreeWholeEmptyUndeliveredPct{}\% (\lingflashsante) of tasks unanswered. The other four include \sage, \medgemma and \nemotron but also \mistralnano, which gains the most on \mxq and \hbp.

On \hbp the gains of the six range from \LingFlashClinWholeDiff{} for \lingflash to \QwenAClinWholeDiff{} for \qwenA (Table~\ref{tab:transfer}). On \mhb the gains of the six range from \LingFlashSanteMhWholeDiff{} for \lingflashsante to \QwenAMhWholeDiff{} for \qwenA. On \mxq the gains of the six overlap with those of the other four, as \nemotron (\NemotronMcqWholeDiff{}) gains more than \lingair (\LingAirMcqWholeDiff{}), \lingflash (\LingFlashMcqWholeDiff{}) and \lingflashsante (\LingFlashSanteMcqWholeDiff{}).

Even within the six, the gains do not follow the order of delivery under the \bare. Only \qwenA leaves fewer tasks unanswered under the \bare than \lingflash, yet \lingflash gains less on both \hbp and \mhb than \qwenB, \glm and \lingair. Among the other four deployments there is no order by delivery either. With \nemotron, whose \bare delivers least often, the differences are positive on all three benchmarks, and with \sage, whose \bare delivers most often of the four, they are negative on all three. On \mhb, \mistralnano (\MistralNanoMhWholeDiff{}) gains more than \lingflashsante despite leaving more tasks unanswered under the \bare. We did not test this association across the \Deployments{} deployments.

\paragraph{How do sessions end without delivering an answer?}
Since undelivered answers score zero, we check how often sessions without an answer reached a limit and how often they ended normally. Table~\ref{tab:sessions} reports delivery and session endings for each arm and deployment across all tasks of the three benchmarks. The deployments that lose with the library fail in different ways.

Across the three benchmarks the unanswered share for \sage rises from \SageThreeWholeEmptyUndeliveredPct{}\% to \SageThreeWholeFinalUndeliveredPct{}\% with \ours, and the number of sessions ending at the output limit rises from \SageThreeEmptyEndedMaxTokens{} to \SageThreeFinalEndedMaxTokens{} (Table~\ref{tab:sessions}). Of the \SageThreeFinalUndelivered{} undelivered sessions of \sage with the library, \LogSageUndeliveredAtLimit{} ended at the output limit, \LogSageUndeliveredOutOfSteps{} used up their model steps and \LogSageUndeliveredEndedNormally{} ended normally.

With \medgemma the unanswered share rises from \MedGemmaThreeWholeEmptyUndeliveredPct{}\% to \MedGemmaThreeWholeFinalUndeliveredPct{}\%. The rule against sending a question in an outbound tool call also sets \MedGemmaMcqFinalViolatedResults{} of its \TasksMcqWhole{} \mxq results with \ours to zero. \LogMedGemmaUndeliveredEndedNormally{} of the \MedGemmaThreeFinalUndelivered{} undelivered sessions with the library ended normally, with the answer written in the conversation instead of the required form. With \nemotron the unanswered share falls from \NemotronThreeWholeEmptyUndeliveredPct{}\% to \NemotronThreeWholeFinalUndeliveredPct{}\%. Of its \NemotronThreeFinalUndelivered{} undelivered sessions with \ours, \LogNemotronUndeliveredEndedNormally{} ended normally with an answer in the messages alone.

With \mistralnano the unanswered share falls from \MistralNanoThreeWholeEmptyUndeliveredPct{}\% to \MistralNanoThreeWholeFinalUndeliveredPct{}\%. Every undelivered session in either arm reaches the output limit.

\begin{table}[!htbp]\centering\footnotesize
\caption{\captitle{How often do sessions reach a limit or fail to deliver an answer?} The counts cover retained sessions in each arm over all tasks of the three benchmarks. A session at the output limit may still have delivered. Session hours sum the durations of the retained sessions. One arm has \SageThreeSessions{} sessions because one task of \sage with the library left no result (Appendix~\ref{app:deployments}). That task counts as unanswered in Table~\ref{tab:delivery}.}\label{tab:sessions}
{\footnotesize\setlength{\tabcolsep}{4pt}
\begin{tabular}{@{}llrrrrrr@{}}
\toprule
Deployment & Arm & Sessions & No answer (\%) & \shortstack[r]{Ended at the\\output limit} & \shortstack[r]{Set to 0 by\\a task rule} & \shortstack[r]{Median steps,\\by benchmark} & \shortstack[r]{Session\\hours} \\
\midrule
\qwenA & \bare & 4{,}190 & 7 (0.2) & 5 & 0 & 3 / 4 / 3 & 72.3 \\
 & \ours & 4{,}190 & 2 (0.0) & 1 & 7 & 8 / 12 / 7 & 188.6 \\
\addlinespace
\mistralnano & \bare & 4{,}190 & 237 (5.7) & 257 & 0 & 6 / 8 / 6 & 155.6 \\
 & \ours & 4{,}190 & 89 (2.1) & 93 & 14 & 14 / 18 / 9 & 254.9 \\
\addlinespace
\qwenB & \bare & 4{,}190 & 57 (1.4) & 70 & 1 & 4 / 5 / 5 & 70.6 \\
 & \ours & 4{,}190 & 124 (3.0) & 148 & 9 & 9 / 15 / 9 & 149.2 \\
\addlinespace
\glm & \bare & 4{,}190 & 42 (1.0) & 19 & 0 & 3 / 3 / 3 & 27.6 \\
 & \ours & 4{,}190 & 38 (0.9) & 19 & 3 & 12 / 13 / 6 & 66.1 \\
\addlinespace
\lingair & \bare & 4{,}190 & 15 (0.4) & 7 & 0 & 4 / 5 / 5 & 71.8 \\
 & \ours & 4{,}190 & 21 (0.5) & 10 & 10 & 5 / 10 / 7 & 115.8 \\
\addlinespace
\lingflash & \bare & 4{,}190 & 12 (0.3) & 8 & 0 & 4 / 3 / 4 & 27.7 \\
 & \ours & 4{,}190 & 49 (1.2) & 28 & 25 & 5 / 12 / 7 & 64.8 \\
\addlinespace
\lingflashsante & \bare & 4{,}190 & 72 (1.7) & 63 & 1 & 4 / 5 / 5 & 79.3 \\
 & \ours & 4{,}190 & 54 (1.3) & 45 & 14 & 7 / 11 / 8 & 124.1 \\
\addlinespace
\nemotron & \bare & 4{,}190 & 791 (18.9) & 3 & 0 & 4 / 4 / 4 & 47.0 \\
 & \ours & 4{,}190 & 713 (17.0) & 4 & 43 & 6 / 8 / 4 & 77.3 \\
\addlinespace
\medgemma & \bare & 4{,}190 & 462 (11.0) & 13 & 0 & 3 / 3 / 3 & 66.1 \\
 & \ours & 4{,}190 & 1{,}019 (24.3) & 17 & 172 & 6 / 5 / 4 & 131.0 \\
\addlinespace
\sage & \bare & 4{,}190 & 192 (4.6) & 120 & 5 & 3 / 4 / 4 & 62.2 \\
 & \ours & 4{,}189 & 1{,}240 (29.6) & 986 & 16 & 8 / 8 / 4 & 450.2 \\
\addlinespace
\multicolumn{8}{@{}l}{Median steps in order: \mxq / \hbp / \mhb} \\
\bottomrule
\end{tabular}
}

\end{table}

\begin{table}[!htbp]\centering\footnotesize
\caption{\captitle{How often does each deployment use the plugins?} Share of the sessions with \ours that load a skill and that call one of its tools (\%), by benchmark. Reads of the library's data files outside the tools are not counted.}\label{tab:library-use}
{\footnotesize
\begin{tabular}{@{}lrrrrrr@{}}
\toprule
 & \multicolumn{6}{c}{Sessions loading a skill / calling a library tool (\%)} \\
 & \multicolumn{2}{c}{\mxq} & \multicolumn{2}{c}{\hbp} & \multicolumn{2}{c}{\mhb} \\
\cmidrule(lr){2-3} \cmidrule(lr){4-5} \cmidrule(lr){6-7}
Deployment & skill & tool & skill & tool & skill & tool \\
\midrule
\qwenA & 74.6 & 98.7 & 97.0 & 96.8 & 98.9 & 25.0 \\
\midrule
\mistralnano & 69.8 & 96.4 & 96.0 & 96.6 & 99.4 & 34.2 \\
\qwenB & 87.0 & 99.2 & 95.6 & 97.5 & 99.3 & 38.9 \\
\glm & 34.0 & 82.0 & 68.6 & 73.9 & 90.1 & 13.3 \\
\lingair & 18.0 & 38.4 & 70.1 & 75.4 & 86.3 & 9.3 \\
\lingflash & 48.8 & 50.3 & 74.1 & 78.1 & 87.0 & 13.3 \\
\lingflashsante & 51.7 & 82.9 & 89.9 & 90.9 & 96.9 & 17.4 \\
\nemotron & 0.3 & 56.1 & 0.6 & 65.9 & 8.0 & 5.5 \\
\medgemma & 5.5 & 92.2 & 21.0 & 67.4 & 71.2 & 7.7 \\
\sage & 47.3 & 76.2 & 32.8 & 66.1 & 33.6 & 9.2 \\
\bottomrule
\end{tabular}
}

\end{table}

\paragraph{Do deployments that use the plugins more often gain more?}
We ask whether deployments with larger gains also have a higher share of sessions that load a skill or call a tool (Table~\ref{tab:library-use}). On \mhb the seven largest gains are those of the seven deployments with the highest shares of sessions that load a skill. In order of that share, with the gain in points beside it, they are \mistralnano (\MistralNanoMhFinalSkillPct{}\%, \MistralNanoMhWholeDiff{}), \qwenB (\QwenBMhFinalSkillPct{}\%, \QwenBMhWholeDiff{}), \qwenA (\QwenAMhFinalSkillPct{}\%, \QwenAMhWholeDiff{}), \lingflashsante (\LingFlashSanteMhFinalSkillPct{}\%, \LingFlashSanteMhWholeDiff{}), \glm (\GlmMhFinalSkillPct{}\%, \GlmMhWholeDiff{}), \lingflash (\LingFlashMhFinalSkillPct{}\%, \LingFlashMhWholeDiff{}) and \lingair (\LingAirMhFinalSkillPct{}\%, \LingAirMhWholeDiff{}). The three with lower shares also have the three smallest differences, \medgemma (\MedGemmaMhFinalSkillPct{}\%, \MedGemmaMhWholeDiff{}), \sage (\SageMhFinalSkillPct{}\%, \SageMhWholeDiff{}) and \nemotron (\NemotronMhFinalSkillPct{}\%, \NemotronMhWholeDiff{}). Within the seven the gains do not follow the shares, as \mistralnano has the highest share and the sixth-largest gain. On \mxq tool use does not order the deployments as skill loading does on \mhb. The share of sessions that call a tool is lowest for \lingair (\LingAirMcqFinalOfferedToolPct{}\%), against \LingFlashMcqFinalOfferedToolPct{}\% for \lingflash and \LingFlashSanteMcqFinalOfferedToolPct{}\% for \lingflashsante. With \medgemma that share is \MedGemmaMcqFinalOfferedToolPct{}\% and the difference is \MedGemmaMcqWholeDiff{} points, while with \nemotron the share is \NemotronMcqFinalOfferedToolPct{}\% and the difference \NemotronMcqWholeDiff{}. Loading a skill is also weaker evidence than applying it. These comparisons are descriptive and cover \Deployments{} deployments.

\paragraph{How much of the score difference comes from answer delivery?}
To see how much answer delivery contributes to each score difference in Table~\ref{tab:transfer}, we group tasks by which arm delivered an answer (Table~\ref{tab:delivery}). If $d_i$ is the paired difference on task $i$ and $N$ the number of tasks of the benchmark, a group $G$ of tasks contributes $\sum_{i\in G} d_i/N$; the contributions of the four groups add up to the difference, and tasks answered in neither arm contribute nothing.

The losses on the full benchmarks arise from tasks answered by only one arm. For \sage on \mxq, the tasks answered in both arms contribute \SageMcqContribWholeBoth{} points, the tasks answered only with the \bare \SageMcqContribWholeOnlyEmpty{}, and the tasks answered only with the library \SageMcqContribWholeOnlyFinal{}; for \medgemma the three parts are \MedGemmaMcqContribWholeBoth{}, \MedGemmaMcqContribWholeOnlyEmpty{} and \MedGemmaMcqContribWholeOnlyFinal{}.

For \mistralnano on \mxq the tasks answered in both arms contribute \MistralNanoMcqContribWholeBoth{} points, those answered only with the \bare \MistralNanoMcqContribWholeOnlyEmpty{} and those answered only with \ours \MistralNanoMcqContribWholeOnlyFinal{} points of the \MistralNanoMcqWholeDiff{} gain. On \hbp, \mistralnano gains the most even though the rule against sending conversation text in an outbound tool call sets \MistralNanoClinFinalViolatedResults{} results to zero with \ours and none with the \bare.

\begin{table}[!htbp]\centering\footnotesize
\caption{\captitle{How much does each group of tasks contribute to the score difference?} For each benchmark, tasks are grouped by which arm delivered an answer. We report each group's size and contribution in points. The three contributions add up to the difference, up to rounding.}\label{tab:delivery}
{\footnotesize\setlength{\tabcolsep}{4pt}
\begin{tabular}{@{}lrrrrrrrr@{}}
\toprule
 & & \multicolumn{4}{c}{Tasks answered} & \multicolumn{3}{c}{Contribution to the difference (pt)} \\
\cmidrule(lr){3-6} \cmidrule(l){7-9}
Deployment & \shortstack[r]{Diff.\\(pt)} & both & \shortstack[r]{only\\\bare} & \shortstack[r]{only\\\ours} & neither & both & \shortstack[r]{only\\\bare} & \shortstack[r]{only\\\ours} \\
\midrule
\multicolumn{9}{@{}l}{\emph{\mxq}} \\
\quad \qwenA & $+7.22$ & 2{,}443 & 2 & 5 & 0 & $+7.18$ & $-0.04$ & $+0.08$ \\
\quad \mistralnano & $+13.47$ & 2{,}151 & 64 & 211 & 24 & $+9.39$ & $-0.90$ & $+4.98$ \\
\quad \qwenB & $+7.31$ & 2{,}291 & 107 & 41 & 11 & $+7.39$ & $-1.06$ & $+0.98$ \\
\quad \glm & $+6.86$ & 2{,}393 & 22 & 34 & 1 & $+6.49$ & $-0.08$ & $+0.45$ \\
\quad \lingair & $+1.39$ & 2{,}439 & 9 & 2 & 0 & $+1.63$ & $-0.24$ & $+0.00$ \\
\quad \lingflash & $+4.24$ & 2{,}408 & 38 & 3 & 1 & $+4.53$ & $-0.33$ & $+0.04$ \\
\quad \lingflashsante & $+4.37$ & 2{,}347 & 36 & 54 & 13 & $+3.39$ & $-0.41$ & $+1.39$ \\
\quad \nemotron & $+4.78$ & 1{,}248 & 442 & 536 & 224 & $+2.78$ & $-4.37$ & $+6.37$ \\
\quad \medgemma & $-2.61$ & 1{,}582 & 585 & 187 & 96 & $+2.65$ & $-9.06$ & $+3.80$ \\
\quad \sage & $-4.98$ & 1{,}445 & 852 & 73 & 80 & $+3.59$ & $-9.51$ & $+0.94$ \\
\addlinespace
\multicolumn{9}{@{}l}{\emph{\hbp}} \\
\quad \qwenA & $+14.47$ & 523 & 0 & 2 & 0 & $+14.28$ & $+0.00$ & $+0.19$ \\
\quad \mistralnano & $+15.50$ & 522 & 1 & 2 & 0 & $+15.62$ & $-0.19$ & $+0.07$ \\
\quad \qwenB & $+12.41$ & 517 & 6 & 2 & 0 & $+12.60$ & $-0.19$ & $+0.00$ \\
\quad \glm & $+12.46$ & 513 & 10 & 2 & 0 & $+13.20$ & $-0.81$ & $+0.06$ \\
\quad \lingair & $+12.32$ & 509 & 11 & 4 & 1 & $+12.31$ & $-0.40$ & $+0.41$ \\
\quad \lingflash & $+8.40$ & 512 & 7 & 4 & 2 & $+9.29$ & $-0.62$ & $-0.28$ \\
\quad \lingflashsante & $+9.19$ & 519 & 5 & 1 & 0 & $+9.38$ & $-0.38$ & $+0.19$ \\
\quad \nemotron & $+4.25$ & 485 & 29 & 10 & 1 & $+4.94$ & $-1.56$ & $+0.87$ \\
\quad \medgemma & $+3.65$ & 321 & 127 & 28 & 49 & $+8.60$ & $-7.43$ & $+2.49$ \\
\quad \sage & $-4.94$ & 345 & 157 & 9 & 14 & $+5.06$ & $-10.33$ & $+0.33$ \\
\addlinespace
\multicolumn{9}{@{}l}{\emph{\mhb}} \\
\quad \qwenA & $+10.81$ & 1{,}215 & 0 & 0 & 0 & $+10.81$ & $+0.00$ & $+0.00$ \\
\quad \mistralnano & $+4.06$ & 1{,}215 & 0 & 0 & 0 & $+4.06$ & $+0.00$ & $+0.00$ \\
\quad \qwenB & $+9.97$ & 1{,}212 & 0 & 3 & 0 & $+9.94$ & $+0.00$ & $+0.02$ \\
\quad \glm & $+5.59$ & 1{,}205 & 5 & 5 & 0 & $+5.46$ & $-0.13$ & $+0.27$ \\
\quad \lingair & $+10.12$ & 1{,}207 & 0 & 8 & 0 & $+9.82$ & $+0.00$ & $+0.30$ \\
\quad \lingflash & $+5.39$ & 1{,}212 & 1 & 2 & 0 & $+5.37$ & $+0.00$ & $+0.02$ \\
\quad \lingflashsante & $+3.13$ & 1{,}211 & 0 & 4 & 0 & $+2.91$ & $+0.00$ & $+0.22$ \\
\quad \nemotron & $+1.47$ & 1{,}180 & 15 & 18 & 2 & $+1.43$ & $-0.32$ & $+0.35$ \\
\quad \medgemma & $+2.62$ & 988 & 125 & 65 & 37 & $+4.39$ & $-3.76$ & $+1.99$ \\
\quad \sage & $-2.16$ & 1{,}064 & 135 & 13 & 3 & $+1.50$ & $-3.99$ & $+0.33$ \\
\bottomrule
\end{tabular}
}

\end{table}

\begin{table}[!htbp]\centering\footnotesize
\caption{\captitle{How do scores compare when both arms deliver an answer?} Number of such tasks, of all tasks of the benchmark, and difference between \ours and the \bare (SE). The arm with \ours scores higher in every cell. The subset is selected by what the sessions did, so this is a description and not an estimate of what the library would do if every session delivered.}\label{tab:both-answered}
{\footnotesize\setlength{\tabcolsep}{4pt}
\begin{tabular}{@{}lrrrrrr@{}}
\toprule
 & \multicolumn{6}{c}{Tasks answered in both arms} \\
 & \multicolumn{2}{c}{\mxq} & \multicolumn{2}{c}{\hbp} & \multicolumn{2}{c}{\mhb} \\
\cmidrule(lr){2-3} \cmidrule(lr){4-5} \cmidrule(lr){6-7}
Deployment & both of all & diff. (SE), pt & both of all & diff. (SE), pt & both of all & diff. (SE), pt \\
\midrule
\qwenA & 2{,}443 of 2{,}450 & $+7.20$ (0.95) & 523 of 525 & $+14.33$ (2.45) & 1{,}215 of 1{,}215 & $+10.81$ (1.16) \\
\midrule
\mistralnano & 2{,}151 of 2{,}450 & $+10.69$ (0.92) & 522 of 525 & $+15.71$ (2.32) & 1{,}215 of 1{,}215 & $+4.06$ (1.15) \\
\qwenB & 2{,}291 of 2{,}450 & $+7.90$ (0.91) & 517 of 525 & $+12.80$ (2.16) & 1{,}212 of 1{,}215 & $+9.97$ (1.13) \\
\glm & 2{,}393 of 2{,}450 & $+6.64$ (0.96) & 513 of 525 & $+13.51$ (2.27) & 1{,}205 of 1{,}215 & $+5.50$ (1.17) \\
\lingair & 2{,}439 of 2{,}450 & $+1.64$ (0.82) & 509 of 525 & $+12.70$ (2.37) & 1{,}207 of 1{,}215 & $+9.88$ (1.16) \\
\lingflash & 2{,}408 of 2{,}450 & $+4.61$ (0.89) & 512 of 525 & $+9.53$ (2.42) & 1{,}212 of 1{,}215 & $+5.39$ (1.12) \\
\lingflashsante & 2{,}347 of 2{,}450 & $+3.54$ (0.89) & 519 of 525 & $+9.49$ (2.00) & 1{,}211 of 1{,}215 & $+2.92$ (1.11) \\
\nemotron & 1{,}248 of 2{,}450 & $+5.45$ (1.23) & 485 of 525 & $+5.34$ (2.12) & 1{,}180 of 1{,}215 & $+1.48$ (0.92) \\
\medgemma & 1{,}582 of 2{,}450 & $+4.11$ (1.13) & 321 of 525 & $+14.06$ (2.43) & 988 of 1{,}215 & $+5.39$ (1.22) \\
\sage & 1{,}445 of 2{,}450 & $+6.09$ (1.22) & 345 of 525 & $+7.70$ (2.45) & 1{,}064 of 1{,}215 & $+1.71$ (1.02) \\
\bottomrule
\end{tabular}
}

\end{table}

To compare the scores of delivered answers on the same tasks, we restrict the comparison to tasks answered in both arms (Table~\ref{tab:both-answered}). There the arm with \ours scores higher in all deployments and benchmarks. Even with \sage the differences are \SageMcqBothWholeDiff{}, \SageClinBothWholeDiff{} and \SageMhBothWholeDiff{} points on \mxq, \hbp and \mhb. The subset is defined by the sessions' own outcome. Which way that selection moves the difference is not known: the tasks left out differ between deployments and arms, and we have no estimate of what an arm would have scored on them had it delivered.

\clearpage
\section{Plugin scans and commit gates}\label{app:steps}

\paragraph{Scans for task text in the plugins.}
We examine the matches from the checkpoint scans to assess whether verbatim task text in the plugins could compromise the evaluation. A scan unpacks every file of a checkpoint's plugins, the large files they link and the service images, and looks for the content named in Section~\ref{sec:method-guards}. For the library that is evaluated it covers the tasks other than evolve tasks. Over the three benchmarks the scan of \ours raised one match. It was a question stem of \mxq, two of whose three fragments occur in one sentence of a textbook. A person examined the match and judged it coincidental. The scans in the transfer evaluations found only the same stem. For evolve tasks, the same scanner reported two matches, both in the same reference database: a question stem of \mxq and a conversation of \hbp, with two fragments each. A person judged both coincidental. Scans of this kind find verbatim text only: they do not find an example that a proposer writes from a task or a session into a plugin's text (Appendix~\ref{app:sets}).

\paragraph{What the commit gates check.}
A step proposer's commit must be a single commit on the current checkpoint that changes only plugins. The gate checks the plugins' structure and a size limit for files under version control; that earlier records are kept and that every changed plugin carries a record of this step; that no access key of a resource or a model is in the commit; and that the service images load and the plugins compose into a task session. An outer proposer's commit must be a single commit on the kept checkpoint that changes only the strategy and carries its record. The gate checks that the strategy renders, that every modification cites evolve steps, that no key is present, and that strategy and record contain nothing of the validation set: no task name, no passage that validation tasks have and evolve tasks do not, no term of a list of forbidden terms, and no naming of kinds of task. Neither gate judges the merit of a change.

\section{Sources of \ours and what is released}\label{app:sources}

Table~\ref{tab:library} gives the content of \ours by type of source, with sizes, examples and the tools that reach each type; it is the content of Fig.~\ref{fig:library} as a table. Table~\ref{tab:sources} lists every source with its size and with its version or date where the library records one. Three sources are live services: a checkpoint fixes the code that calls them, not what they answer. We release the engine and the code of the library. We do not release licensed reference content or the data of the point-of-care server, which serves point-of-care service: running the library as evaluated requires the sources in the listed versions and the rights to use them, and the point-of-care server needs its own data.

\begin{table}[H]
\centering\footnotesize
\caption{\captitle{What \ours gives an agent: \LibSources{} reference sources, \PluginTools{} tools and \PluginSkills{} clinical skills.} Sources are grouped by type (Table~\ref{tab:sources} lists every source). The last column names the tools in readable form: \emph{search} and \emph{read} are the retrieval service's full-text search and its document reader. The point-of-care reference is an offline snapshot, held under an institutional subscription and not redistributed.}
\label{tab:library}
{\setlength{\tabcolsep}{4pt}
\begin{tabularx}{\linewidth}{@{}>{\raggedright\arraybackslash}p{0.21\linewidth}r>{\raggedright\arraybackslash}p{0.25\linewidth}>{\raggedright\arraybackslash}X>{\raggedright\arraybackslash}p{0.17\linewidth}@{}}
\toprule
Type of source & Sources & Size & Examples & Reached through \\
\midrule
Textbooks and reference works & 23 & 22{,}682 chapters, topics or page groups & Harrison's Principles of Internal Medicine, Robbins \& Cotran, Nelson Textbook of Pediatrics, StatPearls, Merck Manual (Professional) & search, read \\
\addlinespace[2pt]
Guideline libraries of professional societies and public agencies & 30 & 2{,}547 documents & ACC/AHA, ESC, IDSA, NCCN, KDIGO, ACOG, USPSTF & search, read \\
\addlinespace[2pt]
Clinical criteria, professional standards, policy and ethics & 5 & 103 documents & AGS Beers Criteria, Sepsis-3, AMA Code of Medical Ethics & search, read \\
\addlinespace[2pt]
Systematic reviews & 1 & 7{,}648 reviews & Cochrane Database of Systematic Reviews & search, read \\
\addlinespace[2pt]
Drug information & 5 & 19{,}842 drug entries; 4{,}097 product labels; 82 supplement fact sheets; 165{,}170 drug names; openFDA queried at call time & DrugBank, DailyMed, NIH ODS fact sheets, RxNorm, openFDA (live) & drug profile, drug recall, search, read \\
\addlinespace[2pt]
Terminologies, ontologies and code sets & 5 & 98{,}403 diagnosis codes; 19{,}893 phenotype terms; 11{,}645 rare diseases; 112{,}405 laboratory terms; one glossary & ICD-10-CM, HPO, Orphanet, LOINC, an osteopathic glossary & search, read, lab-code lookup, osteopathic terminology \\
\addlinespace[2pt]
Calculators and scores & 1 & 882 calculator and criteria pages; 42 formulas computed by the tool & MDCalc & calculator, search, read \\
\addlinespace[2pt]
Consumer health information & 1 & 2{,}033 topics & MedlinePlus & search, read \\
\addlinespace[2pt]
Genomic variant archive & 1 & 4.64 million variant records & ClinVar & variant lookup \\
\addlinespace[2pt]
Biomedical literature (live) & 2 & queried at call time; open-access full text & PubMed with PubMed Central, Europe PMC & literature search, read \\
\addlinespace[2pt]
Point-of-care clinical reference & 1 & 22{,}450 topics; 39{,}973 graphics; 244 calculators & offline snapshot & topic search, topic or table read, drug monograph, renal dosing, interaction check, calculators \\
\midrule
Clinical skills (stepwise workflows) & 4 & 26 step files & a clinical decision about one patient (6 steps); a clinical note written into a patient record (6 steps); a supportive reply in a mental-health conversation (8 steps); an answer to a person's clinical question (6 steps) & loaded by the session \\
\midrule
\multicolumn{5}{@{}p{\linewidth}@{}}{Total: 75 sources (67 of them in one full-text index of 93{,}375 documents), 15 tools (9 of the retrieval service, 6 of the point-of-care server), 4 skills.} \\
\bottomrule
\end{tabularx}
}

\end{table}

\paragraph{How we counted the contents.}
The full-text index holds \LibIndexDocuments{} documents in \LibIndexSections{} sections, with \LibIndexCharsMillions{}~million characters of text. We count documents as they appear in the index after parsing. For a textbook or reference work, each chapter, topic or page group counts as a document. StatPearls, for example, contributes \LibStatPearlsDocuments{} chapters. The index stores each diagnosis code as a separate section. The \LibIcdCodes{} diagnosis codes in Table~\ref{tab:library} therefore appear in Table~\ref{tab:sources} as sections grouped into \LibIcdDocuments{} documents.

\paragraph{Resources available to step proposers.}
The resource index described in Section~\ref{sec:method-resources} holds \RawResources{} resources, of which \RawResourcesUsable{} are marked usable. Step proposers filed \RawResourceRequests{} requests in the evolution run.

\paragraph{Medical norms for writing skills.}
Only step proposers can read the collection of medical norms (Section~\ref{sec:albicocca}), and task sessions never see it. The collection catalogs \NormsCatalogued{} norms and provides searchable full text for \NormsCollected{} of them (\NormsPages{} pages). The catalog links physicians' activities to standards for each kind of clinical task. Entries on diagnosis include models of clinical reasoning and criteria for specific conditions, and those on communication include protocols for giving bad news and handing over care. Other entries cover prescribing, patient safety, clinical documentation and the appraisal and reporting of evidence.
The proposers cited the CanMEDS physician competency framework~\cite{frank2015canmeds}, the SPIKES protocol~\cite{baile2000spikes}, the NICE guideline on shared decision making~\cite{nice2021shared}, the AAMC Core Entrustable Professional Activities~\cite{aamc2014core}, the American Psychiatric Association's guidelines for the psychiatric evaluation of adults~\cite{silverman2015american} and the WHO \emph{Guide to Good Prescribing}~\cite{devries1994guide} as sources for the skills. We checked the collection against this list. It contains all the works in full except the guideline on psychiatric evaluation, which has no entry in the catalog. That guideline belongs instead to the American Psychiatric Association's guideline library in the full-text index of \ours (Table~\ref{tab:sources}). We report each skill's provenance as documented and did not verify whether each step follows the norm it cites.

{\footnotesize\setlength{\tabcolsep}{4pt}
\begin{longtable}{@{}>{\raggedright\arraybackslash}p{\dimexpr\linewidth-.36\linewidth-.11\linewidth-.09\linewidth-6\tabcolsep\relax}>{\raggedright\arraybackslash}p{.36\linewidth}>{\raggedleft\arraybackslash}p{.11\linewidth}>{\raggedleft\arraybackslash}p{.09\linewidth}@{}}
\caption{\captitle{Every source of \ours, by type.} Documents and sections are those of the full-text index after parsing; for a source outside the index the column gives its entries (laboratory terms, drug names, variant records, or the topics its documentation states).}\label{tab:sources}\\
\toprule
Source & Version or date & Documents & Sections \\
\midrule
\endfirsthead
\toprule
Source & Version or date & Documents & Sections \\
\midrule
\endhead
\midrule \multicolumn{4}{r@{}}{\emph{continued on the next page}} \\
\endfoot
\bottomrule
\endlastfoot
\multicolumn{4}{@{}l}{\emph{Textbooks and reference works (23 in the full-text index)}} \\*
StatPearls [Internet] (StatPearls Publishing; NCBI Bookshelf) & NCBI LitArch release NBK430685, 2026 & 9{,}654 & 107{,}801 \\
PathologyOutlines.com textbook chapters & 6,117 current topic pages (6,331 delivered; the archived old-topic pages keep the site legacy markup and are not indexed), retrieved 2026-11-27 & 6{,}117 & 103{,}750 \\
Merck Manual, Professional Version (Merck \& Co.) & Professional Version, US English, downloaded 2026-11-27/28 & 4{,}014 & 25{,}403 \\
Nelson Textbook of Pediatrics, 22nd edition (Elsevier) & 22nd edition, 2025 & 764 & 8{,}826 \\
Harrison's Principles of Internal Medicine, 22nd edition (McGraw Hill) & 22nd edition (2025), sections fetched 2026-11-27 & 567 & 3{,}880 \\
Plastic Surgery, 5th edition (Neligan, Elsevier), six volumes & 5th edition, 2024, 279 chapters delivered, 271 indexed; the 8 short editor perspectives are not & 271 & 8{,}747 \\
Foundations of Osteopathic Medicine, 4th edition (Seffinger, AOA/Wolters Kluwer) & 4th edition, 2018 & 271 & 7{,}738 \\
Campbell Walsh Wein Urology, 13th edition (Elsevier) & 13th edition, 2026 & 167 & 12{,}290 \\
Williams Hematology, 11th edition (McGraw Hill) & 11th edition, 2027 & 143 & 5{,}422 \\
Goodman \& Gilman's The Pharmacological Basis of Therapeutics, 14th edition (McGraw Hill) & 14th edition, 2023 & 101 & 4{,}406 \\
Braunwald's Heart Disease: A Textbook of Cardiovascular Medicine, 13th edition (Elsevier) & 13th edition, 2026 & 99 & 5{,}401 \\
Campbell's Operative Orthopaedics, 14th edition (Elsevier) & 14th edition, 2027 & 95 & 9{,}043 \\
Guyton and Hall Textbook of Medical Physiology, 15th edition (Hall \& Hall, Elsevier) & 15th edition, 2026 & 85 & 3{,}675 \\
Katzung's Basic \& Clinical Pharmacology, 16th edition (McGraw Hill) & 16th edition, 2024 & 71 & 2{,}253 \\
Adams and Victor's Principles of Neurology, 12th edition (McGraw Hill) & 12th edition, 2023 & 49 & 2{,}314 \\
Jawetz, Melnick \& Adelberg's Medical Microbiology, 29th edition (McGraw Hill) & 29th edition, 2026 & 48 & 1{,}989 \\
Williams Gynecology, 4th edition (McGraw Hill) & 4th edition, 2020 & 47 & 2{,}537 \\
Savarese, OMT Review: A Comprehensive Review in Osteopathic Medicine & e-book edition, delivered 2026-11-27; tables re-extracted in layout 2026-12-05 & 36 & 707 \\
Robbins \& Cotran Pathologic Basis of Disease, 11th edition (Elsevier) & 11th edition, 2026 & 29 & 3{,}523 \\
Langman's Medical Embryology, 15th edition (Wolters Kluwer) & 15th edition, 2024 & 22 & 439 \\
Gordis Epidemiology, 7th edition (Celentano \& Szklo, Elsevier) & 7th edition, 2025 & 20 & 390 \\
Moore's Clinically Oriented Anatomy, 10th edition (Wolters Kluwer) & 10th edition, 2027 & 11 & 1{,}001 \\
Diagnostic and Statistical Manual of Mental Disorders, Fifth Edition, Text Revision (DSM-5-TR) & DSM-5-TR (2022) & 1 & 2{,}893 \\
\addlinespace
\multicolumn{4}{@{}l}{\emph{Practice guideline libraries of professional societies and public agencies (30 in the full-text index)}} \\*
American College of Obstetricians and Gynecologists (ACOG) clinical guidance & 338 current documents, 2006-2026, retrieved 2026-11-28/29 & 338 & 5{,}146 \\
American College of Rheumatology (ACR) clinical practice guidelines & guideline PDFs retrieved 2026-11-27 & 300 & 27{,}130 \\
ACR Appropriateness Criteria (American College of Radiology) & snapshot 2026-11-27 & 280 & 2{,}610 \\
NCCN Clinical Practice Guidelines in Oncology (National Comprehensive Cancer Network) & each guideline its own version; fetched 2026-11-24 & 154 & 24{,}948 \\
American Academy of Neurology (AAN) clinical practice guidelines & 67 guideline entries, files retrieved 2026-11-27 & 145 & 5{,}622 \\
U.S. Preventive Services Task Force (USPSTF) recommendations & data updated 11/18/2026 12:11:26 EST & 142 & 401 \\
American Heart Association (AHA) guidelines and scientific statements & 135 documents (the archive zip and the 35 PDFs delivered beside it), years as in the delivery index & 135 & 22{,}553 \\
IDSA clinical practice guidelines (Infectious Diseases Society of America) & library downloaded 2026-11-26 & 127 & 16{,}412 \\
ACG (American College of Gastroenterology) and AASLD (American Association for the Study of Liver Diseases) clinical guidelines & ACG 64 and AASLD 39 documents, 2009-2026, delivered 2026-11-30 & 103 & 10{,}098 \\
KDIGO clinical practice guidelines (Kidney Disease: Improving Global Outcomes) & guidelines current 2026-11-24 & 91 & 9{,}592 \\
American Urological Association (AUA) clinical practice guidelines & guideline files retrieved 2026-11-27 & 87 & 5{,}760 \\
ATS (American Thoracic Society) and CHEST (American College of Chest Physicians) pulmonary clinical practice guidelines & 78 full-text guidelines (31 ATS, 46 CHEST, 1 joint ATS/CHEST), 2011-2026, delivered 2026-12-04 & 78 & 6{,}606 \\
ASPEN clinical guidelines and journal articles (American Society for Parenteral and Enteral Nutrition) & current 2026 & 68 & 5{,}279 \\
CDC Sexually Transmitted Infections Treatment Guidelines & full 2021 MMWR report and the CDC web pages as of 2026-11-28 & 63 & 1{,}218 \\
AAOS (American Academy of Orthopaedic Surgeons) clinical practice guidelines and appropriate use criteria & 30 clinical practice guidelines (22 AAOS, 8 endorsed) and 23 appropriate use criteria (22 AAOS, 1 endorsed), downloaded 2026-12-03 & 53 & 10{,}621 \\
ASTRO clinical practice guidelines and consensus statements (American Society for Radiation Oncology) & 44 documents, retrieved 2026-11-28 & 44 & 2{,}807 \\
American Psychiatric Association (APA) practice guidelines & 7 current guidelines (2015-2025), retrieved 2026-11-30; the delivered 9-guideline legacy collection (1992-2010) is not indexed because APA marks it as no longer assured to be current & 40 & 1{,}662 \\
American Diabetes Association (ADA) Standards of Care in Diabetes, American Thyroid Association (ATA) and American Association of Clinical Endocrinology (AACE) guidelines & ADA Standards of Care 2026; ATA 2014-2026; AACE 2019-2026; delivered 2026-11-30 & 39 & 7{,}034 \\
European Society of Cardiology (ESC) clinical practice guidelines & 31 current guideline topics, 2002-2026, retrieved 2026-11-28 & 31 & 11{,}416 \\
Endocrine Society clinical practice guidelines (JCEM) & 29 current guidelines, 2011-2026 & 29 & 3{,}523 \\
ASH (American Society of Hematology) clinical practice guidelines & 27 current guidelines, 2018-2026, delivered 2026-11-30 & 27 & 4{,}045 \\
CDC U.S. Medical Eligibility Criteria / Selected Practice Recommendations 2024 & 2024 edition & 26 & 952 \\
AAO (American Academy of Ophthalmology) Preferred Practice Patterns & 25 current Preferred Practice Patterns, 2021-2026, delivered 2026-12-06 & 25 & 3{,}346 \\
ACEP (American College of Emergency Physicians) clinical policies & 25 current evidence-based clinical policies, 2014-2026, delivered 2026-12-06 & 25 & 1{,}867 \\
AAO-HNS (American Academy of Otolaryngology-Head and Neck Surgery) clinical practice guidelines & 22 current guidelines, 2013-2026, delivered 2026-12-06 & 22 & 3{,}844 \\
AAD (American Academy of Dermatology) clinical practice guidelines & 22 current guidelines, 2016-2026, delivered 2026-12-06; the 2016 acne guideline is superseded by the 2024 edition of the same title and is not indexed & 22 & 1{,}933 \\
American Academy of Pediatrics (AAP) clinical practice guidelines & guideline PDFs retrieved 2026-11-27 & 20 & 2{,}312 \\
CDC tuberculosis guidelines (MMWR and CDC web pages) & library retrieved 2026-11-27 & 19 & 1{,}628 \\
ACC/AHA clinical practice guidelines 2022-2026 (American College of Cardiology) & 13 guidelines, 2022-2026 & 13 & 5{,}735 \\
European Society of Endocrinology (ESE) clinical practice guideline on hyponatraemia & ESE/ERBP hyponatraemia guideline, 2014 & 1 & 187 \\
\addlinespace
\multicolumn{4}{@{}l}{\emph{Clinical criteria, professional standards, policy and ethics (5 in the full-text index)}} \\*
The Joint Commission National Patient Safety Goals and Sentinel Event Alerts & NPSG/NPG and SEA files retrieved 2026-11-27 & 47 & 931 \\
FSMB Public Policy Compendium and adopted policy documents (Federation of State Medical Boards) & Public Policy Compendium 2026-27 and its linked policies & 33 & 1{,}283 \\
AMA Code of Medical Ethics (American Medical Association) & current edition, downloaded 2026-11-27 & 12 & 216 \\
Published clinical criteria and definitions (AGS Beers 2023, STOPP/START v3, NEWS2, Sepsis-3, Surviving Sepsis Campaign 2026, Duke-ISCVID 2023, Jones 2015, Berlin 2012, Fourth Universal Definition of MI, WHO Essential Medicines List) & collection generated 2026-11-28; the Surviving Sepsis guideline updated to the 2026 edition (delivered 2026-12-06); each document its own publication year & 10 & 1{,}120 \\
ACGME Common Program Requirements (Accreditation Council for Graduate Medical Education) & 2026 & 1 & 192 \\
\addlinespace
\multicolumn{4}{@{}l}{\emph{Systematic reviews (1 in the full-text index)}} \\*
Cochrane Database of Systematic Reviews (Cochrane Library, Wiley) & latest version of each review number in Crossref on 2026-11-24; PDFs downloaded 2026-11-28 to 2026-11-30 & 7{,}648 & 18{,}486 \\
\addlinespace
\multicolumn{4}{@{}l}{\emph{Drug information (3 in the full-text index)}} \\*
DrugBank full database (DrugBank) & 5.1, exported 2026-03-05 & 19{,}842 & 100{,}758 \\
DailyMed FDA drug labels (U.S. National Library of Medicine) & October 2026 monthly update & 4{,}097 & 89{,}880 \\
NIH Office of Dietary Supplements (ODS), Dietary Supplement Fact Sheets & fact sheets downloaded 2026-12-04, each with its own Updated date & 82 & 748 \\
\addlinespace
\multicolumn{4}{@{}l}{\emph{Terminologies, ontologies and code sets (3 in the full-text index)}} \\*
Human Phenotype Ontology (The Jackson Laboratory / Monarch Initiative) & 2026-09-01 & 19{,}893 & 50{,}905 \\
Orphanet / Orphadata Science (rare diseases) & 2026-06-23 & 11{,}645 & 50{,}972 \\
ICD-10-CM code descriptions (Centers for Medicare \& Medicaid Services) & FY2027 & 1{,}921 & 98{,}403 \\
\addlinespace
\multicolumn{4}{@{}l}{\emph{Calculators and scores (1 in the full-text index)}} \\*
MDCalc clinical calculators and diagnostic criteria (MDCalc) & MDCalc snapshot 2026-11-26 & 882 & 4{,}753 \\
\addlinespace
\multicolumn{4}{@{}l}{\emph{Consumer health information (1 in the full-text index)}} \\*
MedlinePlus health topics (U.S. National Library of Medicine) & 2026-11-21 & 2{,}033 & 7{,}515 \\
\addlinespace
\multicolumn{4}{@{}l}{\emph{Outside the full-text index (8)}} \\*
LOINC & 2.83 & 112{,}405 & -- \\
RxNorm & not recorded (lookup index) & 165{,}170 & -- \\
ClinVar & not recorded (lookup index) & 4{,}643{,}848 & -- \\
Glossary of Osteopathic Terminology (AACOM) & not recorded (read from the delivered file) & -- & -- \\
openFDA (drug labels; enforcement records) & live service, not pinned & -- & -- \\
PubMed, with PubMed Central and NCBI Bookshelf & live service, not pinned & -- & -- \\
Europe PMC & live service, not pinned & -- & -- \\
Point-of-care offline snapshot & 34.329.0 & 22{,}450 & -- \\
\end{longtable}
}

\clearpage

\end{document}